\documentclass[11pt]{article}
\usepackage[margin=1in]{geometry}
\usepackage[numbers,sort&compress]{natbib}
\usepackage{graphicx}
\usepackage{rotating}
\usepackage{longtable}
\usepackage[section]{placeins}
\usepackage{booktabs}
\usepackage{xcolor}
\usepackage[colorlinks=true,allcolors=blue]{hyperref}
\newcommand{\data}[1]{\section*{Code and data availability}#1}
\newcommand{\roles}[1]{\section*{Author contributions}#1}
\newcommand{\AIuse}[1]{\section*{Use of generative AI}#1}

\title{FragBART: fragment-masked denoising for molecular generation with SAFE}
\author{Ajay MNV Penmatsa* \and Neerav Kaushal*}
\date{}

\begin{document}
\maketitle
\begin{center}
*Department of Data Science, Michigan Technological University, Houghton, MI 49931, USA\\
\texttt{apenmats@mtu.edu} \quad \texttt{kaushal@mtu.edu}
\end{center}

\begin{abstract}
Chemical language models for molecular generation have largely relied on atom-level string representations, while fragment-aware models remain comparatively limited. Here we introduce FragBART, to our knowledge the first encoder-decoder molecular generator pretrained on Sequential Attachment-based Fragment Embedding (SAFE) strings using whole chemical fragments as the masking unit of a denoising objective. Across 75 models spanning 25 corruption settings, we show that unconditional generation depends critically on exposing the model to fully masked encoder inputs during training: without this exposure, raw Frechet ChemNet Distance (FCD) is 15- to 84-fold worse. Under a shared evaluation protocol, FragBART reproduces 61\% fewer training molecules and yields 21\% more genuinely novel molecules than a SAFE decoder-only model trained on identical data, with no detectable difference in raw FCD after correction for multiple comparisons. However, direct reconstruction experiments reveal that the fragment-level objective does not produce strong fragment-level competence. Withheld fragments are recovered only 5-19\% of the time, approximately twice a cross-molecule permutation baseline, while complete molecules are almost never reconstructed and validity increases as more of the input is masked. These results indicate that fragment-masked denoising primarily learns a prior over whole molecules rather than a reliable fragment-infilling capability. More broadly, they show that a chemically meaningful denoising objective does not necessarily produce the chemically meaningful capability it appears to train.
\end{abstract}


\section{Introduction}\label{sec:intro}
Deep learning generative models are now central to de novo molecular design~\cite{gomez-bombarelliAutomaticChemicalDesign2018,sanchez-lengelingInverseMolecularDesign2018,chengMolecularDesignDrug2021}, and among the most widely used are sequence models trained on string representations of molecules~\cite{seglerGeneratingFocusedMolecule2018,bagalMolGPTMolecularGeneration2022,grisoniChemicalLanguageModels2023}. Such models are trained on a corpus of molecular strings, sample new strings, and parse those strings back into molecular structures. Most of these models operate on the Simplified Molecular Input Line Entry System (SMILES)~\cite{weiningerSMILESChemicalLanguage1988}, a string notation built by traversing a molecule atom by atom, or on one of its variants. DeepSMILES~\cite{oboyleDeepSMILESAdaptationSMILES} rewrites ring and branch syntax to reduce the number of invalid strings. Self-referencing embedded strings (SELFIES)~\cite{krennSelfreferencingEmbeddedStrings2020, krennSELFIESFutureMolecular2022} use a grammar in which every string decodes to a valid molecule, which removes invalidity as a failure mode. GroupSELFIES~\cite{chengGroupSELFIESRobust2023} extends SELFIES by allowing predefined chemical groups to act as single tokens while keeping the guarantee of chemical validity. These notations differ in how they handle validity and in how large a unit they treat as a token. None of them, however, makes an arbitrary chemically meaningful substructure a contiguous span of the string without a fixed, user-supplied group vocabulary. This matters for fragment-based molecular design. In SMILES and most of its variants, the atoms of a scaffold or a linker are not guaranteed to be contiguous, so the substructure cannot be selected, masked or generated as one span. Scaffold decoration and linker design have therefore relied on purpose-built architectures, constrained decoding, or specialized masking schemes~\cite{arus-pousSMILESbasedDeepGenerative2020, imrieDeepGenerativeModels2020, yangSyntaLinkerAutomaticFragment2020, zhaoScaffoldSelectionScaffold2007, langevinScaffoldConstrainedMolecularGeneration2020}.

\begin{figure}[t]
\centering
\includegraphics[width=0.7\textwidth,alt={Diclofenac drawn as a molecular structure with three cut bonds marked, beside its SAFE string split into four colour-matched fragment blocks.}]{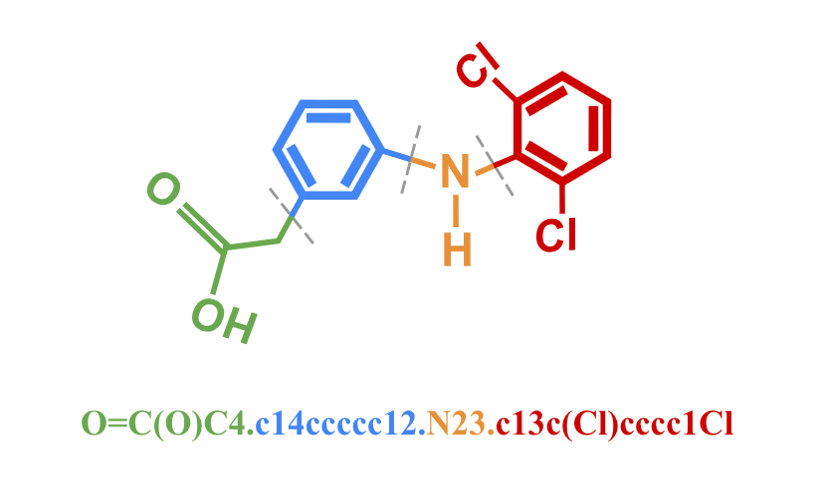}
\caption{\textbf{SAFE representation of Diclofenac}. SAFE cuts the molecule into BRICS fragments, here a dichlorophenyl ring, a phenylene ring, a carboxymethyl group and a central nitrogen, with dashed lines marking the three cut bonds. Each fragment is written as a SMILES-like block and the blocks are joined by dots. The cut bonds are kept as matching ring-closure digits shared between blocks (here 2, 3 and 4), which act as attachment points. Colors link each fragment to its block in the string. Because every fragment is a contiguous span, a whole fragment can be masked or generated as a single unit.}
\label{fig:safe}
\end{figure}

Sequential Attachment-based Fragment Embedding (SAFE)~\cite{noutahiGottaBeSAFE2024} is a distinct encoding that removes this obstacle. A SAFE string is a valid SMILES string that is rewritten as a sequence of fragment blocks corresponding to chemical substructures. A molecule is first cut into fragments by a slicing scheme such as BRICS~\cite{degenArtCompilingUsing2008}, MMPA~\cite{tyrchanMatchedMolecularPair2016}, or RECAP~\cite{lewellRECAPRetrosyntheticCombinatorialAnalysis1998}, and each fragment is written as its own SMILES-like block. The blocks are joined into a single string and separated by a dot. Each bond that is cut is kept as a pair of matching ring-closure digits that appear in the two blocks it used to connect, so the digits act as attachment points. Figure~\ref{fig:safe} shows this for diclofenac (SMILES: \texttt{O=C(O)Cc1ccccc1Nc1c(Cl)cccc1Cl}), which encodes to SAFE: \texttt{O=C(O)C4.c14ccccc12.N23.c13c(Cl)cccc1Cl}. The string contains four blocks, which are a dichlorophenyl ring, a phenylene ring, a carboxymethyl group and a nitrogen. The digits 2, 3 and 4 mark the three cut bonds. The nitrogen block closes digits 2 and 3, so it reconnects the two rings, and digit 4 joins the carboxymethyl group to the phenylene ring. A standard SMILES parser reads the string directly, and removing the dots and resolving the digits returns the original molecule, so SAFE carries the same information as SMILES. What changes is that each fragment is a contiguous span of the string, and the order of the blocks carries no chemical meaning. This has two consequences. Tasks that depend on fragments, such as scaffold decoration, linker design and scaffold morphing, become ordinary sequence completion, with no need for graph-decoding machinery. It also gives a chemically defined unit to operate on, which is a whole fragment rather than an arbitrary run of characters. We use that unit as the masking unit in this work.

To our knowledge, only two generative models have been built on SAFE. SAFE-GPT~\cite{noutahiGottaBeSAFE2024}, the companion model of the original work, is a GPT-2~\cite{radfordLanguageModelsAre2019a} style decoder trained with next-token prediction on 1.1 billion SAFE strings curated from ZINC~\cite{irwinZINCaFreeDatabase2005} and UniChem~\cite{chambersUniChemUnifiedChemical2013}. Being decoder-only, it never reconstructs a withheld fragment from bidirectional context, because autoregressive generation conditions only on what has already been generated to its left. GenMol~\cite{leeGenMolDrugDiscovery2025} takes a different route, using a BERT-style~\cite{devlinBERTPretrainingDeep2019} masked discrete diffusion model over SAFE sequences with fragment remasking at inference time as its optimization procedure. Whole fragment remasking there is an inference-time operation, applied repeatedly during sampling as part of its optimization loop, rather than a pretraining objective.

A different line of work asks how a sequence model should be pretrained rather than how it should be built. BART~\cite{lewisBARTDenoisingSequencetoSequence2019} established that an encoder-decoder trained to reconstruct text corrupted by a noising function outperforms purely autoregressive pretraining on generation quality, with text infilling, which collapses a variable-length span to a single mask token, the most effective single noise type. Chemformer~\cite{irwinChemformerPretrainedTransformer2022}, BARTSmiles~\cite{chilingaryanBartSmilesGenerativeMasked2024} and MolGen~\cite{fangDomainAgnosticMolecularGeneration2024} apply this objective to molecules, the first two on SMILES and the third on SELFIES. In all three, the masking unit is a token span bearing no relationship to chemical structure, and none of the three provides a procedure for sampling a molecule unconditionally, since all were built for sequence-to-sequence tasks in which an input molecule is always supplied. The same representation underlies FragBERTa~\cite{kaushalFragBERTaFragmentawareMolecular2026}, an encoder-only model pretrained on SAFE with token-level masked language modeling for property prediction, which leaves the generative question open.

An encoder-decoder denoising objective on SAFE whose masking unit is fragment boundaries rather than token spans has, to our knowledge, not been explored. To this extent, we ask three questions:

\begin{enumerate}
\item Can an encoder-decoder pretrained on SAFE generate molecules unconditionally and robustly? If it does, what does the corruption process have to supply during training for it to do so?
\item How does such a model compare, at equal footing, with published generators trained on the same data split?
\item A fragment-denoising objective nominally trains the model to reconstruct withheld fragments. Does it in fact learn that task, and what does the comparison reveal about the metrics used to judge generators?
\end{enumerate}

In this work, we address these questions with a controlled study and present FragBART, a BART-based encoder-decoder pretrained on SAFE strings generated from molecules in the GuacaMol~\cite{brownGuacaMolBenchmarkingModels2019} dataset, with whole BRICS fragments as the masking unit. The corruption process is governed by two parameters: the probability that the encoder input is replaced entirely by a single mask token during training and the fraction of content tokens masked otherwise. We train three models with different random seeds at each of the 25 combinations of these two parameters and select the configuration with the lowest mean validation raw Frechet ChemNet Distance (FCD)~\cite{preuerFrechetChemNetDistance2018}. The selected configuration is then evaluated against seven published molecular generators under a shared scoring protocol, with the three models closest to FragBART in representation and architecture sampled under identical settings taken from the published defaults of the decoder-only baseline rather than tuned for FragBART. Models are evaluated on ten generation metrics that include validity, uniqueness, novelty, yield, genuine yield, internal diversity of molecules and of their scaffolds, seed recovery, the GuacaMol Kullback-Leibler (KL) divergence score~\cite{kullbackInformationSufficiency1951, brownGuacaMolBenchmarkingModels2019} and raw FCD. Group differences on the primary outcomes are tested with Welch analysis of variance~\cite{welchCOMPARISONSEVERALMEAN1951} and Games-Howell~\cite{games1976pairwise} post-hoc comparisons, which do not assume equal variances across models. Four results follow:

\begin{enumerate}

\item Unconditional generation requires that the model be shown fully masked encoder inputs during training. With no such exposure, raw validation FCD ranges from 11 to 49. Raising this exposure to 15\% of training examples brings FCD to between 0.70 and 0.85, an improvement of 15- to 61-fold when the fraction of content tokens masked otherwise is held fixed, and further exposure up to 60\% lowers FCD by a further 0.14 to 0.25, while novelty falls from about 0.97 to 0.95. The effect is therefore a threshold rather than a dose-response, and validity alone does not reliably diagnose it, since the model with no full-mask exposure that masks 75\% of content tokens otherwise keeps a validity of 0.95 while its FCD is 15 times that of the same setting with 15\% exposure. Within the working regime, corruption strength moves the model along a reproducible fidelity-novelty frontier.

\item Against the SAFE decoder-only model trained on identical data, tokenizer, step budget and sampler, FragBART raises novelty from 0.863 to 0.947, raises genuine yield from 6,338 to 7,654 per 10,000 attempts, and reduces the number of training molecules it reproduces from 1,350 to 528, a 61\% reduction, while the difference in raw FCD is 0.034 and does not survive correction for multiple comparisons. Against SMILES-LSTM~\cite{seglerGeneratingFocusedMolecule2018}, a recurrent baseline predating this line of work, FragBART is ahead on validity, yield, novelty and genuine yield, and behind only on distributional fidelity, with raw FCD of 0.562 against 0.456. Among the four models whose raw FCD is below 1, FragBART produces the highest genuine yield.

\item The training objective teaches reconstruction only weakly. Given a molecule with fragments withheld, FragBART recovers between 5\% and 19\% of them, roughly twice the 3\% to 8\% an unrelated molecule supplies by chance, and the advantage over chance is near-constant across masking levels. Even when 85\% of the molecule's tokens are visible, it puts back a single withheld fragment 5.1\% of the time against 2.8\% by chance. The complete molecule is reproduced in at most 2 of 500 cases, while validity rises monotonically from 0.920 to 0.992 as more of the input is masked. Fragment masking therefore does not produce a usable reconstruction model, and FragBART behaves largely as an unconditional molecular prior and not as a fragment infiller.

\item Two observations bear on how generators of this kind are benchmarked. Across the models compared here, exact-match novelty overstates structural novelty by 13\% to 59\% once molecules within Tanimoto 0.7 of a training molecule are excluded. The exception is SELF-BART at 0.02\%, which is a symptom rather than an advantage, since a model that generates nothing resembling training chemistry has almost no near-duplicates to exclude. That same model attains the highest novelty and the highest genuine yield in the comparison while reaching a raw FCD of 29.3, so novelty and yield alone cannot establish that a generator has learned a distribution.

\end{enumerate}

FragBART is, to our knowledge, the first reported encoder-decoder molecular generator trained on the fragment-aware SAFE representation, and to use whole chemical fragments rather than arbitrary token spans as the masking unit of a denoising objective. Taken together, the results above establish both a recipe and a caution. The recipe is that such a model can be made to generate molecules unconditionally, provided it is trained on the input it will be given at inference, and that the corruption parameters select an operating point on a fidelity-novelty frontier rather than an optimum. The caution is more general. A chemically meaningful denoising objective does not necessarily produce the chemically meaningful capability it appears to train, and in this case the gap was exposed only by testing the model on the task the objective names, since the denoising loss of the models that fail is in fact lower than that of the model that succeeds. We release all code, trained checkpoints, statistical tests, and generated molecular pools to support further work on fragment-level objectives for molecular generation.


\section{Methods}\label{sec:methods}

\subsection{Molecular representation and fragment masking}

\begin{figure}[!htbp]
\centering
\includegraphics[width=0.95\linewidth,alt={A four-fragment SAFE string with token counts, showing which two fragments the subset-sum search selects and the resulting corrupted encoder input.}]{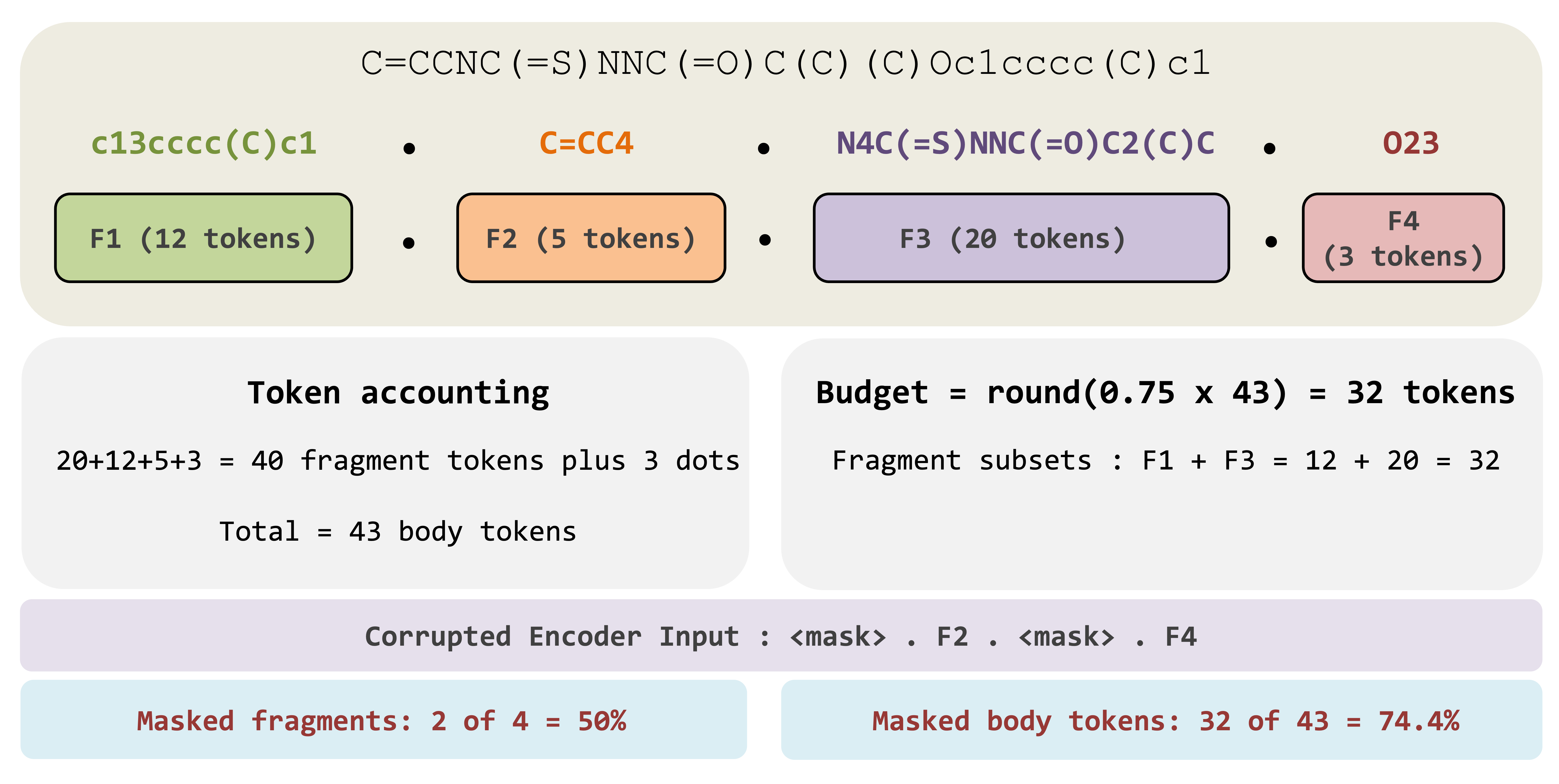}
\caption{\textbf{Fragment masking applied to a sample molecule from the GuacaMol~\cite{brownGuacaMolBenchmarkingModels2019} corpus}. The four fragments are color-coded, and the same colors mark the corresponding blocks of the SAFE string. The corrupted encoder input is produced by the partial-mask branch at \texttt{mask\_fraction}$=0.75$. The four fragments are 12, 5, 20 and 3 tokens long, which with three separator dots gives 43 body tokens. The token budget is $\mathrm{round}(0.75 \times 43) = 32$, and the subset-sum search selects F1 and F3 ($12 + 20 = 32$). Each selected fragment is collapsed to a single \texttt{<mask>} token, so the encoder sees \texttt{<mask>.F2.<mask>.F4}. Although 74.4\% of body tokens are masked, only 2 of 4 fragments (50\%) are, because \texttt{mask\_fraction} is defined on tokens and not on fragments. The decoder is trained to reconstruct the full uncorrupted SAFE string.}
\label{fig:safe-illustration}
\end{figure}

Molecules are represented as SAFE strings, as described in Section~\ref{sec:intro} and illustrated in Figure~\ref{fig:safe}. Each SMILES string is canonicalized with RDKit~\cite{landrumRdkitRdkit2026_03_62026} and converted to SAFE. We verify round-trip fidelity at conversion and molecules that fail BRICS fragmentation, round-trip verification, or RDKit parsing are excluded. The pretraining corruption process operates on whole fragment blocks rather than on individual tokens and two parameters govern it. With probability \texttt{p\_full}, the entire content of the encoder input is replaced by a single mask token, so the encoder sees only the three-token sequence \texttt{<s><mask></s>}, where \texttt{<s>} and \texttt{</s>} mark the start and end of the sequence and \texttt{<mask>} is the mask token (the tokenizer's \texttt{[CLS]}, \texttt{[SEP]} and \texttt{[MASK]}, respectively). This input carries no information about the target molecule and is identical to the prompt used at generation. We refer to this as the full-mask branch. It is the only condition under which the model is trained to produce a molecule from nothing. Otherwise, the partial-mask branch applies, and a target token budget \(t = \max\!\left(1, \mathrm{round}(\texttt{mask\_fraction} \times n)\right)\) is computed from the molecule's total content-token count $n$. An exact subset-sum search over random fragment orderings then selects the set of whole fragments whose combined token length is closest to $t$, with ties broken at random. Each selected fragment span is collapsed to a single mask token. This is shown via an example scenario in Figure~\ref{fig:safe-illustration}.

We retain one element of BART's text-infilling objective which is that a masked span of any length is replaced by a single mask token rather than by one mask token per position. The spans themselves differ. BART draws span lengths from a Poisson distribution and places them at arbitrary positions in the sequence, so a span has no relationship to the structure of what it covers. Here, each span is a whole chemical substructure, so its boundaries are determined by the chemistry rather than sampled. Because selection is matched to a token budget rather than to a fragment count, \texttt{mask\_fraction} should be read as a target fraction of masked \emph{tokens} and not as a target fraction of masked \emph{fragments}. The unit that is masked remains a whole fragment in every case. The token budget determines only how many fragments are selected, never where a mask begins or ends, so no mask ever falls inside a fragment or across a fragment boundary. The two readings coincide only when the fragments of a molecule happen to be similar in length. The decoder is trained to reconstruct the complete, uncorrupted SAFE sequence autoregressively from the corrupted encoder input, as in standard BART pretraining, rather than to fill in only the masked positions.

\subsection{Model architecture, data, and training}

\begin{figure}[!htbp]
\centering
\includegraphics[width=\linewidth,alt={Schematic of FragBART. Left, the training path from a GuacaMol molecule through SAFE conversion and fragment masking into a six-layer encoder and six-layer decoder. Right, the generation path from a fully masked prompt to a decoded molecule and the evaluation metrics.}]{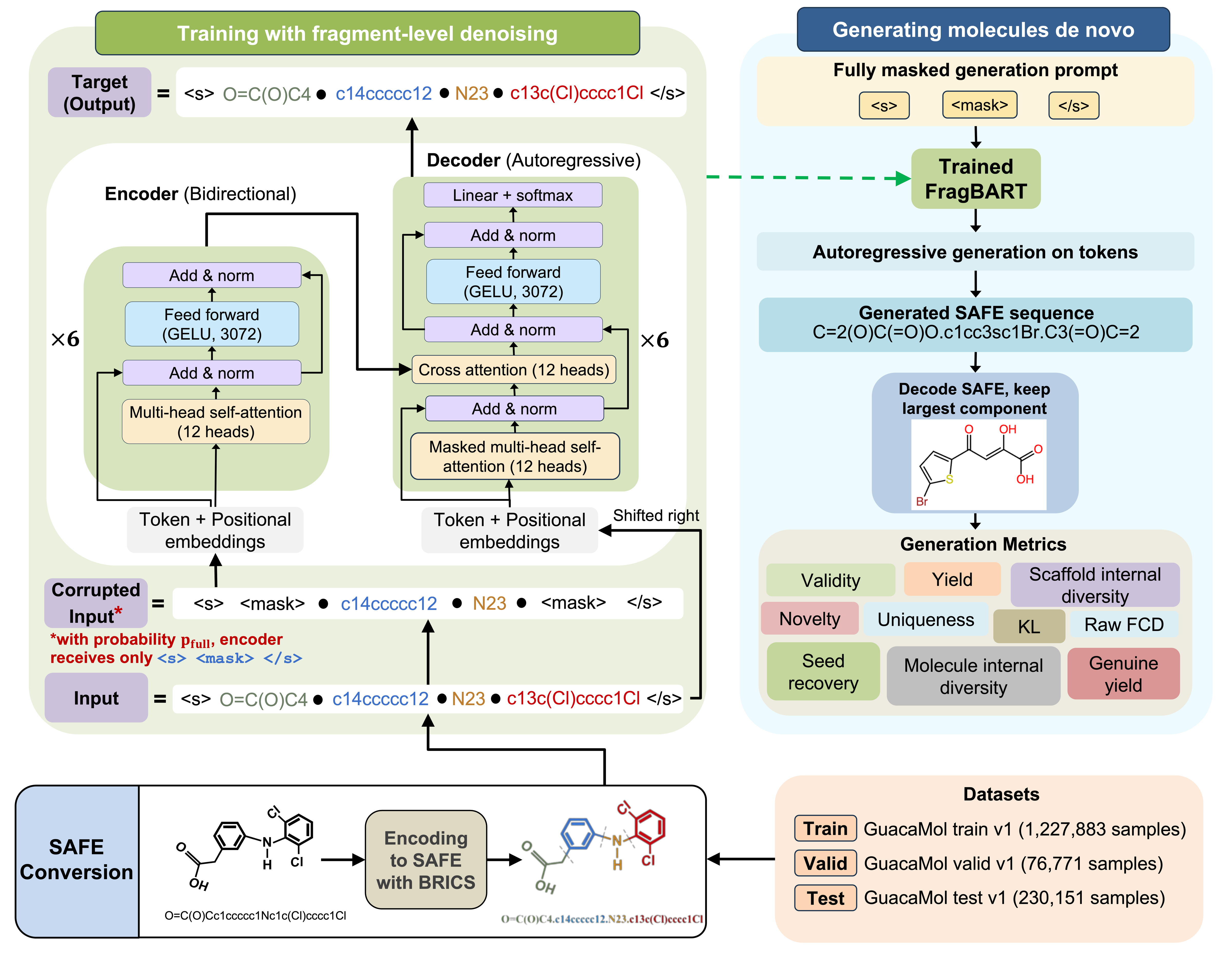}
\caption{\textbf{Overview of FragBART}. \textit{Left:} training with fragment-level denoising. A molecule from the GuacaMol training set is converted to a SAFE string by slicing it into BRICS fragments, and the string is corrupted by replacing whole fragments with single mask tokens. The encoder (six bidirectional layers) reads the corrupted string, and the decoder (six autoregressive layers with cross-attention over the encoder output) is trained to reconstruct the complete uncorrupted string from the target shifted right. Both stacks use a hidden size of 768, 12 attention heads and a feed-forward size of 3,072. With probability \texttt{p\_full}, the encoder input is instead the single-mask prompt \texttt{<s><mask></s>}, which is the same input used at generation. \textit{Right:} unconditional generation. The trained model is given the fully masked prompt and generates a SAFE string autoregressively, which is decoded to a molecule with the largest connected component retained and evaluated on the metrics shown.}
\label{fig:architecture}
\end{figure}

FragBART uses a standard BART encoder-decoder transformer architecture with 6 encoder layers, 6 decoder layers, hidden dimension of 768, 12 attention heads per side, feed-forward dimension of 3072, and GELU activation. The maximum position embedding is 202, matching a maximum sequence length of 200 tokens plus the \texttt{<s>} and \texttt{</s>} tokens. Tokenization uses the original Byte Pair Encoding (BPE) tokenizer pretrained on SAFE~\cite{noutahiGottaBeSAFE2024}, with a vocabulary of 1880 tokens. The model has 101M trainable parameters and is trained from scratch. No pretrained model weights are used at any point. Figure~\ref{fig:architecture} summarizes the model, the training procedure and the generation pipeline.

We train on the GuacaMol training set~\cite{brownGuacaMolBenchmarkingModels2019}. Of its 1,273,104 molecules, 1,227,883 remain after filtering (see Table~\ref{tab:filtering}). The GuacaMol validation set (76,771 molecules) is used only to select the corruption configuration through raw validation FCD, and the test set (230,151 molecules) is held out until the final evaluation, where it serves as the reference for raw FCD and for the physicochemical comparison. Training uses the AdamW optimizer~\cite{loshchilovDecoupledWeightDecay2019} ($\beta_1=0.9$, $\beta_2=0.98$, $\epsilon=10^{-6}$) with a learning rate of $2\times10^{-4}$, 2000 linear warmup steps followed by linear decay, and an effective batch size of 64. Every model is trained for a fixed budget of 15 epochs, which is 287,790 optimizer steps, by which point the validation loss is nearly flat (Figure~\ref{fig:loss-curves}, logarithmic scale). We use no early stopping and validation loss is at its minimum at the final epoch in every run, so the reported checkpoint is the final one and the models are therefore compared at equal compute. All experiments were implemented using PyTorch 2.11.0+cu130 and Hugging Face Transformers 4.52.1. Molecular processing used RDKit 2025.09.06, and SAFE conversion used safe-mol v0.1.14. Training was performed on 6 NVIDIA Blackwell 5000 48G GPUs using BF16 arithmetic.

\begin{table}[!htbp]
\centering
\caption{\textbf{Filtering of data}. Each step is applied to the output of the previous one.}
\label{tab:filtering}
\small
\begin{tabular}{lrr}
\toprule
Filtering step & Excluded & Remaining \\
\midrule
GuacaMol training set & --- & 1,273,104 \\
Duplicate and cross-split identity filtering & 562 & 1,272,542 \\
Failed BRICS fragmentation & 44,134 & 1,228,408 \\
Round-trip verification failure & 522 & 1,227,886 \\
Tokenized length above 200 tokens & 3 & 1,227,883 \\
\bottomrule
\end{tabular}
\end{table}

\subsection{Corruption parameter grid and model selection}
\label{sec:selection}

The corruption process has two free parameters, so we train models at all 25 combinations of \texttt{p\_full} $\in \{0.00, 0.15, 0.35, 0.50, 0.60\}$ and \texttt{mask\_fraction} $\in \{0.15, 0.30, 0.50, 0.60, 0.75\}$. Each combination is trained with three independent random seeds (42, 43, 44), giving 75 models in total, so that variability between training runs can be separated from variability between generation runs. All 75 use the architecture, data and optimizer settings above, and differ only in the two corruption parameters. We select the configuration with the lowest raw FCD against the validation set, averaged over the three training seeds. This is \texttt{p\_full}$=0.60$ and \texttt{mask\_fraction}$=0.75$, which is the minimum of the grid with no tie, and all generation results in this paper use it unless stated otherwise. Headline results are reported from a single pre-specified checkpoint (seed 42) chosen before any test-set evaluation.

\subsection{Comparison models} \label{sec:comparison-models}

We compare FragBART against seven published sequence-based molecular generators spanning three molecular representations and multiple generative architectures, all evaluated under the shared scoring protocol described in Section~\ref{sec:generation}. The primary comparison is against models trained on the GuacaMol split used here, since novelty, yield, genuine yield and seed recovery are all defined against the GuacaMol training set and are interpretable only on that basis. SMILES-LSTM and MolGPT~\cite{bagalMolGPTMolecularGeneration2022} were trained on GuacaMol by their original authors, and we evaluate their released weights directly. The MOSES-family VAE and AAE~\cite{polykovskiyMolecularSetsMOSES2020} were specified for GuacaMol by the benchmark's authors but their trained weights were never released, so we train them on the same split from their published training code. We then extend the comparison beyond this set. SAFE-GPT, GenMol and SELF-BART~\cite{priyadarsiniSELFBARTTransformerbasedMolecular2024} are the models most closely related to FragBART in representation and architecture and are therefore the most informative comparators available, but their released weights reflect corpora between several hundred million and 1.1 billion molecules drawn from ZINC~\cite{tingleZINC22AFreeMultiBillionScale2023}, PubChem~\cite{kimPubChemSubstanceCompound2016} or proprietary mixtures. A novelty value computed for those weights against GuacaMol would measure corpus disjointness rather than generative behavior. Instead of omitting them, we train each on the GuacaMol split under a matched optimizer-step budget, with every model retaining its own published architecture, hyperparameters, tokenizer and representation, so that it is evaluated as its authors specified it but on data that makes the metrics meaningful. We additionally report these three models as released, on the metrics that require no reference set, so that both views are available. We further considered but could not evaluate Chemformer, BARTSmiles and MolGen because none of these provide any procedure for sampling a molecule unconditionally, since all three were built for sequence-to-sequence tasks in which an input molecule is always supplied. SELF-BART and GenMol were additionally designed for corpora two to three orders of magnitude larger than the GuacaMol split, so their from-scratch results characterize those architectures at this data scale rather than at the scale they were built for, and we report them with that in mind. Because sampler settings materially affect every metric, FragBART, SAFE-GPT and SELF-BART, the three models that share a fragment-based or denoising formulation and are therefore the most direct comparators, are sampled under identical settings. We adopt the published defaults of the decoder-only SAFE model (SAFE-GPT) rather than tuning settings for FragBART, so that the shared sampler is not chosen in our favor. The remaining models retain their own documented samplers because GenMol is a masked discrete diffusion model with no equivalent decoding parameters and because MolGPT and SMILES-LSTM are evaluated from released weights. Those models are sampled with their authors' released generation code and default settings, and the exact configurations are in the released repositories.

\subsection{Generation and evaluation} \label{sec:generation}

Molecules are sampled autoregressively from an encoder input of \texttt{<s><mask></s>}, which is the same input the model sees on the full-mask branch during training. A SAFE string can parse as a valid SMILES string while describing more than one disconnected molecular graph, in the same way a SMILES string containing a dot does. We therefore define the generative system as sampling followed by retention of the largest connected component whenever a decoded string yields more than one. Each parseable string then contributes exactly one molecule, as in standard salt stripping, which reflects what such a model would deliver in practice. The same largest-component selection procedure is applied to every model. Every model generates a single stream of 20,000 attempts per generation seed, and all metrics are computed from two windows of that stream. The cascade window is the first 10,000 attempts and supplies every rate-based and count-based metric. The distribution window is the first 10,000 valid molecules from the same stream and supplies the two distribution distances, so that no model is scored on more molecules than another and fidelity is not confounded with validity. We use five generation seeds (42 to 46) and report mean $\pm$ sample standard deviation ($\mathrm{ddof}=1$) across the five streams.

From the cascade window we report the following. \emph{Validity} is the fraction of the 10,000 attempts that parse to a molecule in RDKit after largest-component selection. \emph{Uniqueness} is the number of distinct canonical SMILES as a fraction of valid molecules. \emph{Novelty} is the fraction of unique valid molecules absent from the training corpus by exact canonical match, following the MOSES and GuacaMol convention of deduplicating before the novelty calculation. \emph{Yield} is the resulting count of unique, valid and novel molecules per 10,000 attempts, and \emph{seed recovery} is the complementary count of unique molecules that do appear in the training corpus, so that yield, seed recovery, repeat occurrences and failed attempts together account for all 10,000 attempts. \emph{Genuine yield} restricts yield to molecules whose nearest-neighbor Morgan-fingerprint Tanimoto similarity to the training set is below 0.7, which excludes near-duplicates of training molecules that are novel only by exact match. The 0.7 threshold is a structural near-duplicate cutoff rather than a criterion for activity relevance, since some single-atom and single-bond edits typically leave Morgan similarity above this value. Activity-relevant similarity is fingerprint-dependent and lower for circular fingerprints~\cite{martinStructurallySimilarMolecules2002, jasialActivityrelevantSimilarityValues2016}, so 0.7 is permissive and genuine yield excludes near-duplicates rather than counting pharmacologically distinct molecules. The same threshold and fingerprint are applied to every model. \emph{Internal diversity} (IntDiv, $p=1$)~\cite{benhendaChemGANChallengeDrug2017} is the mean pairwise Morgan-fingerprint Tanimoto distance, computed over all valid molecules in this window with repeat occurrences retained, and reported both over molecules and over their Bemis-Murcko scaffolds~\cite{bemisPropertiesKnownDrugs1996}.

From the distribution window we report fidelity in two ways. Raw FCD is computed against the held-out test set, where lower is better, and GuacaMol's KL-divergence score $S = \frac{1}{10}\sum_{i=1}^{10} \exp(-D_{\mathrm{KL},i})$ is computed over nine physicochemical descriptors plus the internal nearest-neighbor  Morgan-fingerprint Tanimoto similarity distribution, where higher is better. Both retain repeat occurrences and apply no novelty filter, since removing molecules that match the training corpus would remove exactly those closest to the reference distribution and would make these measures a mixture of fidelity and memorization rather than a measure of fidelity alone.

Differences between models on the primary outcomes, which are genuine yield, novelty, and raw FCD, are tested by Welch analysis of variance (ANOVA) with Games-Howell post-hoc comparisons. We use these rather than standard analysis of variance with Tukey post-hoc tests because the models differ substantially in variance, which the equal-variance assumption of the standard tests does not accommodate. The unit of replication is the generation seed (five per model), so these tests quantify sampling variability of a trained checkpoint and not variability across independent training runs. They therefore support statements about the evaluated checkpoints rather than about the training procedures that produced them.


\section{Results}\label{sec:results}

\subsection{Effect of corruption parameters on generation quality}
\label{sec:training-requirements}

\begin{figure}[!htbp]
\centering
\includegraphics[width=\linewidth,alt={Two heatmaps of raw validation FCD and novelty over the 25 corruption settings, and a scatter plot of the fidelity-novelty frontier with the selected setting starred.}]{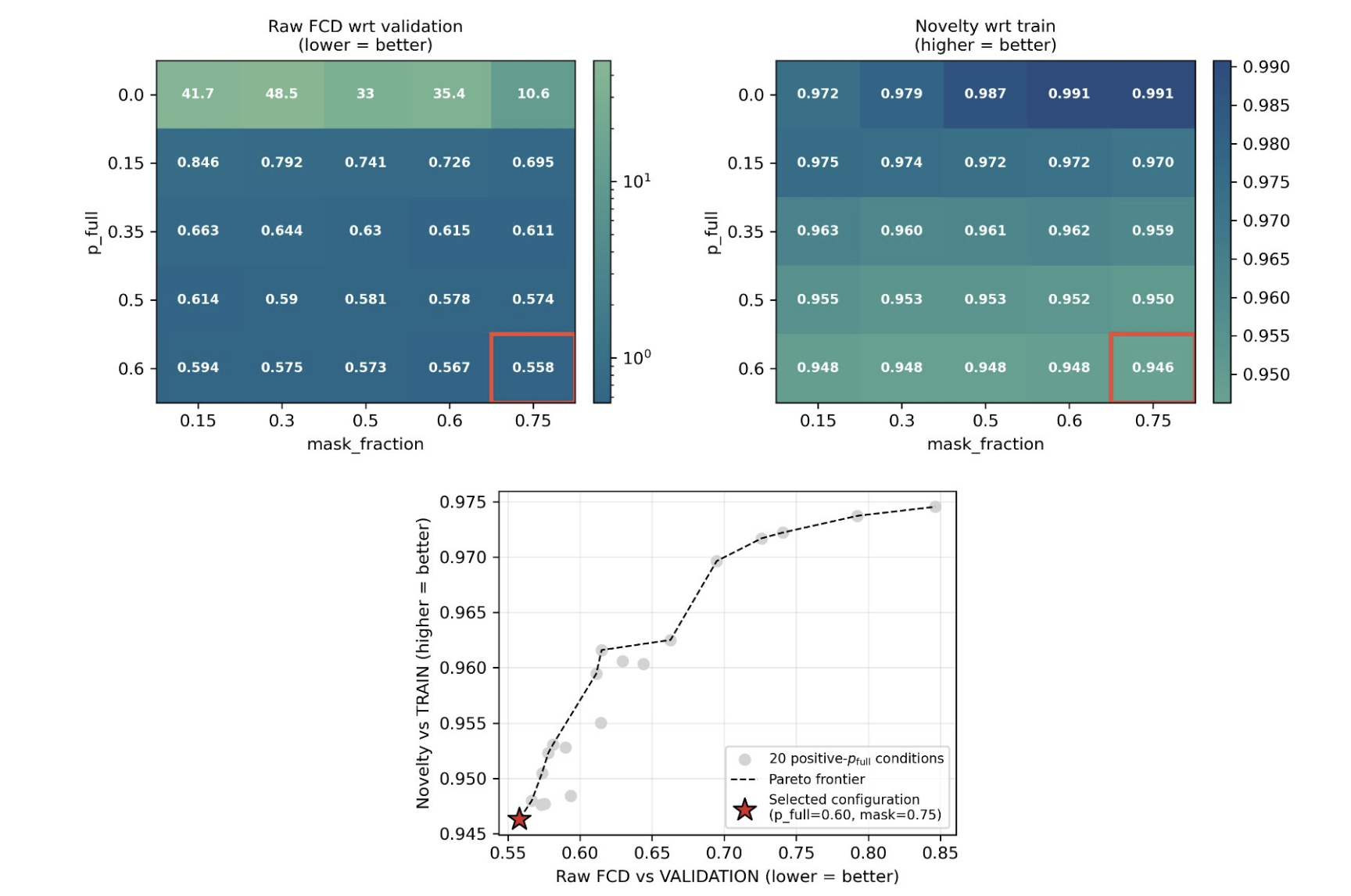}
\caption{\textbf{Corruption parameters govern whether and how well FragBART generates}. \textbf{(top left)} Raw validation FCD across all 25 \texttt{p\_full} and \texttt{mask\_fraction} combinations, shown on a logarithmic color scale. The five \texttt{p\_full}$=0$ settings are separated from the rest by one to two orders of magnitude. \textbf{(top right)} Novelty against the training set for the same 25 settings. The high novelty of the \texttt{p\_full}=0.0 row reflects models that do not reproduce the reference distribution and should not be read as an advantage. \textbf{(bottom)} Fidelity-novelty frontier for the 20 settings with positive \texttt{p\_full}, with the Pareto frontier shown as a dashed line. All values are means over three training seeds. The red boxes in the top panels and the red star in the bottom panel mark the selected configuration, \texttt{p\_full}$=0.60$ and \texttt{mask\_fraction}$=0.75$, which has the lowest raw validation FCD in the grid.}
\label{fig:grid}
\end{figure}

Figure~\ref{fig:grid} shows raw validation FCD, novelty and the fidelity-novelty frontier across all 25 corruption combinations, averaged over three training seeds. The dominant effect is at \texttt{p\_full}$=0.0$. Models never shown a fully masked encoder input during training reach raw validation FCD between 11 and 49, while every model given any such exposure falls between 0.56 and 0.85. Exposure of 15\% of training examples brings FCD to between 0.70 and 0.85, an improvement of 15- to 61-fold at matched \texttt{mask\_fraction}, and exposure of 60\% brings it to between 0.56 and 0.59, an improvement of 19- to 84-fold. Going from 15\% to 60\% therefore lowers FCD by a further 0.14 to 0.25 at matched \texttt{mask\_fraction}. The \texttt{p\_full}$=0.0$ models also produce fewer valid strings, with validity between 0.61 and 0.95 and wide variation across training seeds (Table~\ref{tab:grid}), but the dominant failure is distributional. The strings that do parse do not resemble the reference distribution, which is what we would expect from models asked to generate from an input they have never encountered. Validity alone would not have flagged the failure at \texttt{mask\_fraction}$=0.75$, where it remains 0.950 while FCD is 15 times that of the same setting with 15\% exposure.

Within the \texttt{p\_full}$=0.0$ row the degradation is not uniform. Raw validation FCD stays between 33.0 and 48.5 for masking budgets up to 0.60 and drops to 10.6 only at \texttt{mask\_fraction}$=0.75$, where a model masking three quarters of its content tokens encounters inputs close enough to a bare mask token that it partially learns to generate from near-nothing. What matters is therefore how often the model has had to produce a molecule with little or no encoder information, and \texttt{p\_full} is simply the most direct way to supply that condition. Across the 20 combinations with positive \texttt{p\_full}, the two parameters act differently. Novelty against the training set is governed almost entirely by \texttt{p\_full}, falling from about 0.97 at \texttt{p\_full}$=0.15$ to 0.95 at \texttt{p\_full}$=0.60$ and varying by at most 0.005 across masking budgets within each row. The masking budget instead improves fidelity at almost no cost in novelty, with raw validation FCD falling from 0.846 to 0.695 at \texttt{p\_full}$=0.15$ and from 0.594 to 0.558 at \texttt{p\_full}$=0.60$ as \texttt{mask\_fraction} rises from 0.15 to 0.75. The fidelity-novelty trade-off therefore runs along \texttt{p\_full}, while the masking budget is beneficial throughout the range tested. We select the setting with the lowest raw validation FCD, which is \texttt{p\_full}$=0.60$ and \texttt{mask\_fraction}$=0.75$, and use it for all subsequent results.

The limit of this parameter is worth stating, because it is the obvious alternative to the setting we select. At \texttt{p\_full}$=1$ the encoder input is constant, the encoder output is a fixed vector, and the model reduces to an autoregressive decoder with a learned constant prefix trained by next-token prediction on SAFE, which is the objective of the decoder-only comparison model. The grid shows what moving toward that limit costs. Mean novelty falls monotonically with \texttt{p\_full}, from 0.975 at 0.15 to 0.963 at 0.35, 0.955 at 0.50 and 0.948 at 0.60, against 0.863 for the decoder-only model trained on the same data, so the partial-mask branch has a dose-dependent effect on novelty. Raw validation FCD meanwhile improves by a decreasing amount at each step, by 0.084, then 0.037, then 0.016 at \texttt{mask\_fraction}$=0.75$, so the fidelity remaining between \texttt{p\_full}$=0.60$ and the decoder-only limit is of the order of 0.04. That is comparable to the FCD difference between FragBART and the decoder-only model reported below, which our tests cannot resolve. Within the range tested, raising \texttt{p\_full} therefore trades a measurable novelty advantage for a fidelity gain at the edge of detectability.

\subsection{Generation performance}
\label{sec:performance}

Table~\ref{tab:main} reports generation metrics for FragBART and the comparative generators under the shared protocol of Section~\ref{sec:generation}. We first consider the comparison that isolates architecture and objective at fixed representation, which is FragBART against SAFE-GPT, the decoder-only model trained on identical data, tokenizer, step budget, and sampler. FragBART produces more novel molecules than SAFE-GPT (0.9466 against 0.8634) and reproduces fewer of its own training molecules, recovering 528 distinct training structures per 10,000 attempts against 1,350, a 61\% reduction. Genuine yield, which excludes molecules within Tanimoto 0.7 of a training molecule, is 7,654 against 6,338. Welch analysis of variance across all eight models rejects equality of means on genuine yield, novelty and raw FCD. Games-Howell comparisons separate FragBART from SAFE-GPT on novelty by $+0.0831$ (95\% CI 0.0802 to 0.0861), and on genuine yield, by $+1315.4$ molecules per 10,000 (95\% CI 1267.5 to 1363.3). On raw FCD, the difference is $+0.0341$ (95\% CI 0.0105 to 0.0578), and does not survive the Games-Howell correction ($p_{\mathrm{adj}} = 0.111$), so the two models are not distinguishable on fidelity at this level of replication, and the two are also close on the GuacaMol KL-divergence score at 0.9844 and 0.9853. The gains in novelty and genuine yield therefore come at no fidelity cost that these data can detect. Full test statistics for all models and outcomes are given in Appendix Tables~\ref{tab:welch} and~\ref{tab:games-howell}.

Against SMILES-LSTM, the strongest of the classical baselines, FragBART is ahead on most metrics and behind on fidelity alone. It produces higher validity ($0.9897$ against $0.9612$), higher yield ($9,359$ against $8,931$), higher novelty ($0.9466$ against $0.9296$), and higher genuine yield ($7,654$ against $6,957$; $+696.8$, 95\% CI 652.9 to 740.7), with uniqueness tied. It remains behind on the KL score, at $0.9844$ against $0.9895$, and on raw FCD, at $0.5622$ against $0.4556$ ($+0.1066$, 95\% CI 0.0875 to 0.1257). That a recurrent SMILES model from an earlier generation of methods remains the strongest distribution learner here is consistent with the original GuacaMol study, which reached the same conclusion among its own baselines~\cite{brownGuacaMolBenchmarkingModels2019}. The VAE is the other classical model that matches the reference distribution, at a raw FCD of $0.5583$ that is indistinguishable from FragBART's ($+0.0039$, $p_{\mathrm{adj}} = 1.00$), but it trails on validity ($0.9015$), novelty ($0.8898$) and genuine yield ($6{,}226$). The AAE is clearly weaker, with uniqueness of $0.7644$, novelty of $0.5780$, a raw FCD of $2.540$ and seed recovery of $3{,}207$ per 10,000, consistent with limited coverage of the training distribution. MolGPT records the highest genuine yield of any model besides SELF-BART, at $7{,}877$, and a novelty of $0.9869$, but its raw FCD of $5.641$ and KL score of $0.7195$ show a poor match to the reference distribution. SELF-BART and GenMol reach raw FCD of 29.3 and 19.2 and KL scores of 0.408 and 0.357. SELF-BART simultaneously records the highest novelty in the table at $0.9997$, the highest genuine yield at $9{,}505$, and a seed recovery of 3 molecules per 10,000, meaning it reproduces almost nothing from the training set because it is not generating training-like chemistry at all (FCD 29.3). These architectures were designed for corpora two to three orders of magnitude larger, so their results in panel (a) show how they behave when trained at matched data and compute, and should not be read as a measure of what the architectures achieve at their intended scale. Panel (b) reports them as released, using the metrics that do not depend on the GuacaMol reference set.

\begin{sidewaystable}
\centering
\small
\caption{\textbf{Generation metrics under a shared two-window scoring protocol with matched samplers for the three fragment- and denoising-based transformers}. Each model generates 20,000 raw attempts per generation seed. Cascade metrics (validity, uniqueness, novelty, seed recovery, yield, genuine yield and both internal-diversity scores) use the first 10,000 attempts; raw FCD and the KL score use the first 10,000 valid molecules from the same stream, retaining duplicates and applying no novelty filter. Values are mean $\pm$ sample standard deviation over generation seeds 42--46, with largest-component selection applied before the validity check. FragBART, SAFE-GPT and SELF-BART share temperature 1.0, top-$p$ = 1.0, top-$k$ = 50 and batch size 256; the remaining models retain their documented native samplers. FragBART uses the selected $(p_{\mathrm{full}},\texttt{mask\_fraction}) = (0.60,0.75)$ configuration with training seed 42. Scaffold internal diversity retains acyclic molecules, which have an empty Bemis-Murcko scaffold, by assigning them a fixed pairwise distance. Panel (b) reports the three models most closely related to FragBART from their released weights, using their own published samplers and only the metrics that require no reference set. It is a separate diagnostic and is not part of the matched comparison in panel (a) or of the inferential tests. \textbf{\textit{Values are not boldfaced because no single metric establishes overall generation quality.}}}
\label{tab:main}
\footnotesize
\setlength{\tabcolsep}{3pt}

\textbf{(a) Trained on GuacaMol v1}

\vspace{1.5mm}
\resizebox{\textheight}{!}{%

\begin{tabular}{lcccccccccc}

\toprule
Model & Validity & Uniq. & Novelty & IntDiv & IntDiv & Seed rec. & Yield & Gen. yield & KL & Raw FCD \\
      &          &       &         & (mol)  & (scaf) & /10K      & /10K  & /10K       &    &         \\
\midrule
FragBART (ours) & 0.9897 $\pm$ 0.0007 & 0.9991 $\pm$ 0.0005 & 0.9466 $\pm$ 0.0022 & 0.8858 $\pm$ 0.0002 & 0.8692 $\pm$ 0.0003 & 528.4 $\pm$ 22.0 & 9359.0 $\pm$ 20.6 & 7653.8 $\pm$ 19.5 & 0.9844 $\pm$ 0.0015 & 0.5622 $\pm$ 0.0155 \\
SAFE-GPT & 0.9890 $\pm$ 0.0013 & 0.9993 $\pm$ 0.0003 & 0.8634 $\pm$ 0.0018 & 0.8852 $\pm$ 0.0005 & 0.8687 $\pm$ 0.0007 & 1349.6 $\pm$ 17.4 & 8533.6 $\pm$ 22.6 & 6338.4 $\pm$ 39.0 & 0.9853 $\pm$ 0.0008 & 0.5281 $\pm$ 0.0168 \\
GenMol & 0.9875 $\pm$ 0.0008 & 0.7416 $\pm$ 0.0064 & 0.9286 $\pm$ 0.0019 & 0.7657 $\pm$ 0.0019 & 0.7220 $\pm$ 0.0018 & 522.8 $\pm$ 16.8 & 6800.4 $\pm$ 56.9 & 3529.8 $\pm$ 93.6 & 0.3565 $\pm$ 0.0144 & 19.230 $\pm$ 0.173 \\
SELF-BART & 0.9992 $\pm$ 0.0004 & 0.9517 $\pm$ 0.0034 & 0.9997 $\pm$ 0.0001 & 0.9082 $\pm$ 0.0005 & 0.8956 $\pm$ 0.0005 & 2.6 $\pm$ 1.1 & 9506.6 $\pm$ 37.3 & 9504.8 $\pm$ 37.9 & 0.4082 $\pm$ 0.0048 & 29.343 $\pm$ 0.066 \\
VAE & 0.9015 $\pm$ 0.0029 & 0.9994 $\pm$ 0.0002 & 0.8898 $\pm$ 0.0031 & 0.8855 $\pm$ 0.0005 & 0.8684 $\pm$ 0.0007 & 992.6 $\pm$ 28.3 & 8017.2 $\pm$ 36.5 & 6226.2 $\pm$ 61.5 & 0.9825 $\pm$ 0.0015 & 0.5583 $\pm$ 0.0197 \\
AAE & 0.9940 $\pm$ 0.0008 & 0.7644 $\pm$ 0.0045 & 0.5780 $\pm$ 0.0025 & 0.8669 $\pm$ 0.0004 & 0.8475 $\pm$ 0.0009 & 3206.6 $\pm$ 27.5 & 4391.2 $\pm$ 27.9 & 1784.0 $\pm$ 28.8 & 0.9372 $\pm$ 0.0011 & 2.540 $\pm$ 0.057 \\
MolGPT & 0.9313 $\pm$ 0.0020 & 0.9792 $\pm$ 0.0009 & 0.9869 $\pm$ 0.0011 & 0.8639 $\pm$ 0.0006 & 0.8693 $\pm$ 0.0009 & 119.8 $\pm$ 10.1 & 8999.0 $\pm$ 22.4 & 7876.6 $\pm$ 24.3 & 0.7195 $\pm$ 0.0099 & 5.641 $\pm$ 0.052 \\
SMILES-LSTM & 0.9612 $\pm$ 0.0013 & 0.9994 $\pm$ 0.0003 & 0.9296 $\pm$ 0.0022 & 0.8869 $\pm$ 0.0005 & 0.8709 $\pm$ 0.0008 & 676.0 $\pm$ 21.0 & 8930.8 $\pm$ 26.5 & 6957.0 $\pm$ 35.5 & 0.9895 $\pm$ 0.0014 & 0.4556 $\pm$ 0.0075 \\
\bottomrule
\end{tabular}}

\vspace{5mm}

\textbf{(b) As released}

\vspace{1.5mm}
\begin{tabular}{lcccc}
\toprule
Model & Validity & Uniqueness & IntDiv (mol) & IntDiv (scaf) \\
\midrule
SAFE-GPT & 0.9337 $\pm$ 0.0027 & 0.9998 $\pm$ 0.0001 & 0.8786 $\pm$ 0.0005 & 0.8662 $\pm$ 0.0011 \\
GenMol & 0.9985 $\pm$ 0.0003 & 0.9502 $\pm$ 0.0021 & 0.8156 $\pm$ 0.0004 & 0.7877 $\pm$ 0.0009 \\
SELF-BART & 0.9899 $\pm$ 0.0015 & 0.9976 $\pm$ 0.0004 & 0.8891 $\pm$ 0.0004 & 0.9064 $\pm$ 0.0004 \\
\bottomrule
\end{tabular}
\end{sidewaystable}

Two features of Table~\ref{tab:main} bear on how generators of this kind are judged. The first is the gap between yield and genuine yield, which is the fraction of nominally novel molecules that are near-duplicates of a training molecule. It is 12.5\% for MolGPT, 18.2\% for FragBART, 22.1\% for SMILES-LSTM, 22.3\% for the VAE, 25.7\% for SAFE-GPT, 48.1\% for GenMol and 59.4\% for the AAE. Exact-match novelty therefore overstates structural novelty by 13\% to 59\% depending on the model, and the ordering it implies is not the ordering genuine yield gives. The second is SELF-BART, which leads both the novelty and the genuine-yield columns while reaching a raw FCD of 29.3 and a KL score of 0.408. Among the four models whose raw FCD is below 1, FragBART produces the highest genuine yield, and three of those four are statistically indistinguishable from one another on fidelity. Taken together, these observations show that novelty and yield alone cannot establish that a generator has learned a distribution, and that a model can top both columns while matching no reference distribution at all.

\begin{figure}[!t]
\centering
\includegraphics[width=0.95\linewidth,alt={Nine panels comparing distributions of molecular weight, LogP, TPSA, QED, synthetic accessibility, hydrogen-bond donors and acceptors, rotatable bonds and ring count for generated and test molecules.}]{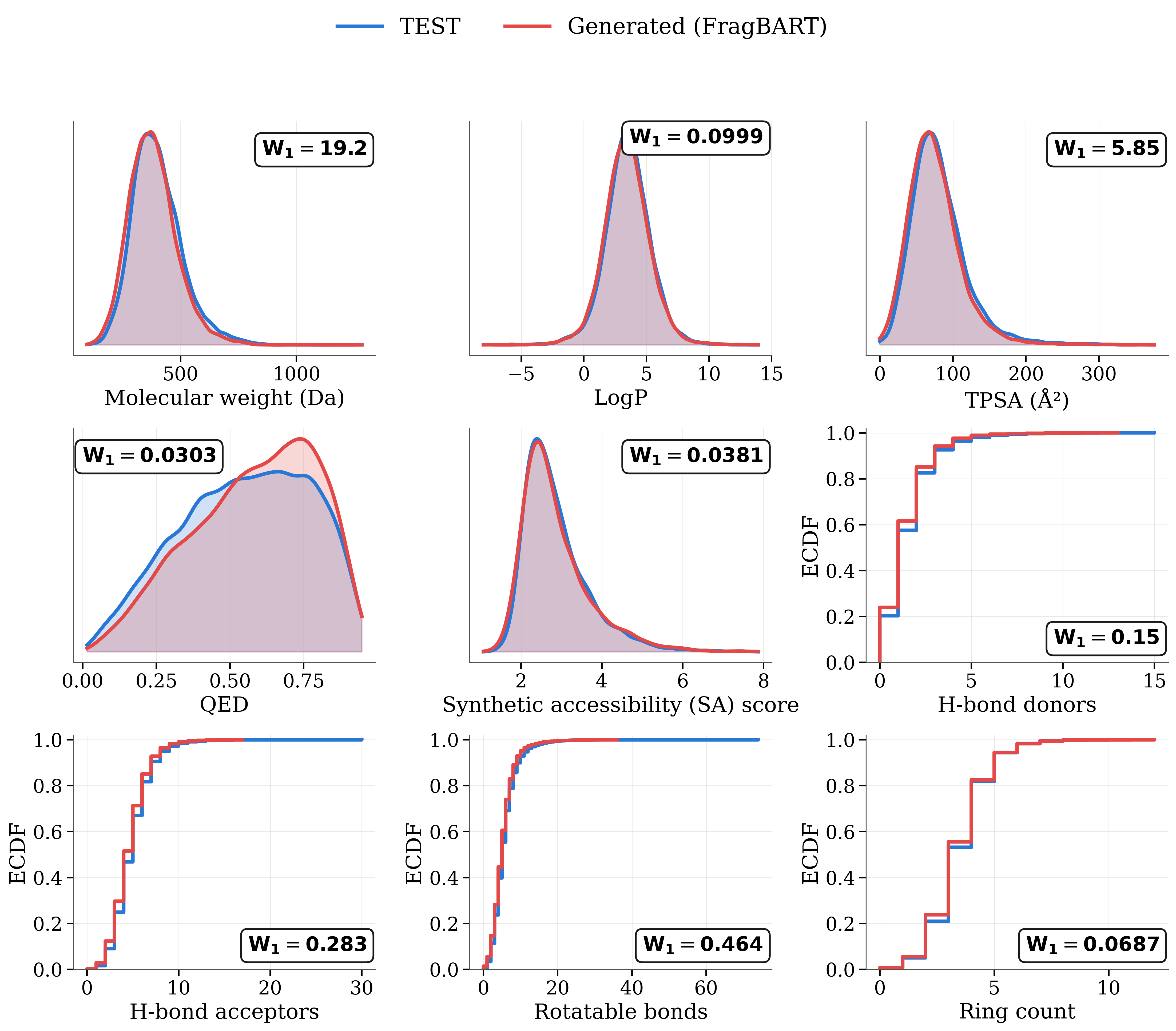}
\caption{\textbf{Physicochemical property distributions for FragBART-generated molecules (red, $n=10,000$) against GuacaMol test molecules (blue, $n=10,000$).} The generated set comprises 10,000 unique molecules drawn after pooling generation seeds 42 to 44 from the training seed 42 checkpoint. $W_1$ is the Wasserstein-1 distance in each descriptor's own units and is not comparable across panels.}

\label{fig:property-dists}
\end{figure}

\begin{figure}[!htbp]
\centering
\includegraphics[width=0.65\linewidth,alt={Three generated molecular structures shown beside their nearest training-set neighbours, each pair annotated with its Tanimoto similarity.}]{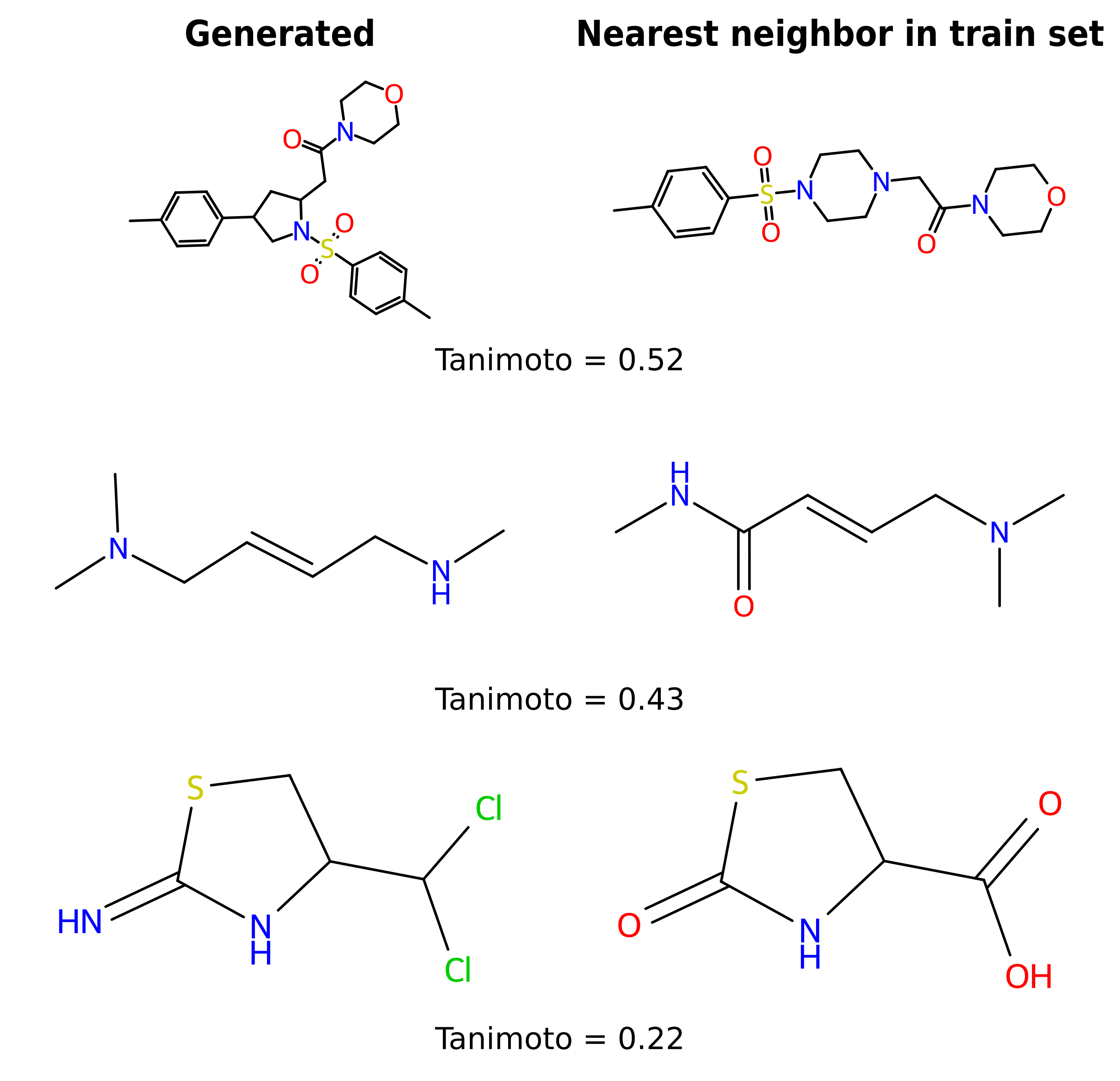}
\caption{\textbf{Three representative generated molecules} and their nearest training-set neighbor by Morgan-fingerprint Tanimoto similarity, with the similarity annotated.}
\label{fig:neighbor-gallery}
\end{figure}

\FloatBarrier
Figure~\ref{fig:property-dists} compares nine physicochemical descriptors between 10,000 molecules generated with FragBART and an equal-size GuacaMol test sample. Overlap is close on most descriptors, with small Wasserstein-1 distances. The exception is quantitative estimate of drug-likeness (QED), where generated molecules score higher than the reference, at means of 0.584 and 0.544. Bemis-Murcko scaffold frequencies and BRICS fragment frequencies give cosine similarities of 0.883 and 0.998 against the test sample, with each BRICS fragment type counted once per molecule. Figure~\ref{fig:neighbor-gallery} shows representative generated molecules, each paired with its nearest molecule in the training set by Morgan-fingerprint Tanimoto similarity. The examples were chosen by MaxMin diversity picking from generated molecules that do not appear in the training set, so that they are structurally diverse. Their similarity to the nearest training molecule ranges from 0.22 to 0.52, so even the closest of them differs substantially from anything in the training corpus.

Finally, we ask whether the model uses its masked-input pathway as the training objective intends. FragBART is trained to reconstruct a complete SAFE string after whole fragments have been masked, rather than to predict only the masked fragments. We corrupted 500 held-out validation molecules with the training-time partial-mask procedure at five values of \texttt{mask\_fraction}, decoded each corrupted input greedily, and compared the output with the original molecule at both the fragment and the whole-molecule level (Table~\ref{tab:reconstruction}). The model does recover withheld fragments above chance, but only just. Recovery ranges from 0.051 to 0.185 against a chance rate of 0.028 to 0.084, a ratio near two at every masking level. The apparent rise in recovery as more is masked is largely arithmetic, since the chance rate rises in step with the number of fragments withheld, from 1.57 to 4.14 per molecule, leaving the advantage over chance roughly constant. The most informative case is the mildest one. At \texttt{mask\_fraction}$=0.15$ the encoder is shown roughly 85\% of the molecule's tokens and typically withholds a single fragment, and the model puts it back 5.1\% of the time against 2.8\% by chance. Whatever signal the objective imparts is therefore too weak to assemble a molecule. The complete SAFE string is reproduced in at most 2 of the 500 cases, graph-equivalent recovery of the largest component is no higher, and mean whole-molecule similarity to the original stays between 0.238 and 0.274 across the entire range.

Validity moves in the opposite direction. As \texttt{mask\_fraction} rises from 0.15 to 0.75, validity rises monotonically from 0.920 to 0.992. A model that was filling holes should fill small holes most reliably and should return something resembling the molecule it was given. FragBART does neither. Fragment masking, in other words, produces a weak fragment-level signal and not a reconstruction model.

\begin{table}[!htbp]
\centering
\caption{\textbf{Reconstruction after partial fragment masking on 500 held-out validation molecules, decoded greedily without sampling.} The FragBART checkpoint uses $(p_{\mathrm{full}},\texttt{mask\_fraction}) = (0.60,0.75)$ and training seed 42. \emph{Frags} is the mean number of fragments withheld per molecule. \emph{Validity} is the fraction of decoded outputs yielding a valid largest component. Fragment-level columns report the mean fraction of withheld fragments reappearing among the BRICS fragments of the decoded string, and the mean maximum Morgan similarity between each withheld fragment and any fragment of that string, both compared before component selection and ignoring attachment-point numbering. Values in parentheses are the chance rate, obtained by pairing each molecule's withheld fragments with the decoded string of a different molecule at the same masking level. This captures the recovery attributable to fragment frequency but not any further structure shared across the corpus, so it is a lower bound on the true chance rate. Whole-molecule columns report exact agreement of the complete SAFE strings before component selection, agreement of largest-component canonical graphs without stereochemistry, and mean whole-molecule Morgan similarity after largest-component selection among valid outputs (460, 461, 476, 490 and 496 molecules respectively). All other columns use all 500 cases.}
\label{tab:reconstruction}
\small
\setlength{\tabcolsep}{5pt}
\begin{tabular}{lcccccccc}
\toprule
 & & & \multicolumn{2}{c}{Fragment level} & \multicolumn{3}{c}{Whole molecule} \\
\cmidrule(lr){4-5}\cmidrule(lr){6-8}
\texttt{mask\_fraction} & Frags & Validity & Recovery & Tanimoto & Exact SAFE & Graph-equiv. & Tanimoto \\
\midrule
0.15 & 1.57 & 0.920 & 0.051 (0.028) & 0.181 (0.152) & 0.000 & 0.002 & 0.247 \\
0.30 & 2.25 & 0.922 & 0.064 (0.034) & 0.229 (0.181) & 0.000 & 0.002 & 0.269 \\
0.45 & 2.85 & 0.952 & 0.104 (0.054) & 0.285 (0.218) & 0.000 & 0.000 & 0.274 \\
0.60 & 3.39 & 0.980 & 0.113 (0.061) & 0.316 (0.242) & 0.002 & 0.002 & 0.238 \\
0.75 & 4.14 & 0.992 & 0.185 (0.084) & 0.428 (0.295) & 0.004 & 0.004 & 0.244 \\
\bottomrule
\end{tabular}
\end{table}

\section{Discussion and Conclusions}\label{sec:discussion}

We introduced FragBART, a BART-style encoder-decoder pretrained on SAFE strings with whole BRICS fragments as the masking unit, characterized it across a 25-condition corruption grid with three training seeds per condition, and compared it against seven published generators under a shared scoring protocol with matched samplers for the most closely related models. Three findings carry most of the weight. Unconditional generation from such a model requires that it be shown fully masked encoder inputs during training. The resulting model produces the most genuinely novel molecules of any generator here that matches the reference distribution, with substantially less reproduction of its training set than the decoder-only model on the same representation. And the objective produces a molecular prior rather than the fragment-completion capability it nominally specifies.

The third of these deserves to be stated carefully, because the model is not simply ignoring its encoder. It recovers withheld fragments at roughly twice the cross-molecule permutation baseline at every masking level, so the objective does impart some fragment-level signal. What it does not impart is enough of it to be useful. Even at the mildest corruption, where the encoder is shown most of the molecule and typically withholds a single fragment, that fragment comes back only a few percent of the time. Across the whole range the complete molecule is almost never reproduced, and what the model returns bears little resemblance to what it was given. Meanwhile validity rises monotonically as information is removed. Read alongside the close agreement between generated and reference physicochemical distributions, the picture is of a competent unconditional prior that has not acquired the local, structured capability its objective describes. This sits in a useful relationship to existing work on denoising objectives. DOBF~\cite{roziereDOBFDeobfuscationPreTraining2021} argues that masked language modeling on programming source code is too easy, since structural regularity lets a model predict masked tokens from shallow cues without deep understanding. Fragment-masked denoising on SAFE fails in the opposite direction. The objective is largely unsolved, because a withheld BRICS fragment is frequently under-determined by its context. Many chemically reasonable fragments satisfy the same attachment labels, so a model minimizing reconstruction loss has little incentive to commit to the specific one that was removed and learns the marginal distribution over plausible completions instead.

The training signal gives no warning of any of this. Models trained at \texttt{p\_full}$=0$ reach a \textit{lower} denoising loss than the selected configuration and converge just as smoothly (Figure~\ref{fig:loss-curves}), while generating molecules at a raw validation FCD nearly twenty times worse. The two losses are not directly comparable, because each is evaluated on the corruption mixture its own model was trained with and the \texttt{p\_full}$=0$ model never faces the hardest case, which is precisely the point. Denoising loss cannot be used to compare corruption settings or to anticipate generative quality, and a practitioner reading the curves alone would select the model that fails.

The requirement for full-mask exposure follows from the same observation. Train–inference mismatch arising from masked pretraining has been recognized in other domains. BarcodeMAE~\cite{safariEnhancingDNAFoundation2025}, for example, explicitly addresses the distribution shift created when mask tokens occur during pretraining but are absent from downstream encoder inputs. Our mismatch is different: unconditional generation presents the encoder with an all-mask input, so our remedy is to expose the model directly to that inference-time input during training. What is new here is the magnitude. Without full-mask exposure, raw validation FCD is 15 to 84 times worse at matched masking budget, which is a failure rather than a degradation, and neither the training loss nor validity gives a reliable warning. The gradient within the \texttt{p\_full}$=0$ row, where FCD improves from 48.5 to 10.6 as the masking budget rises, shows that the relevant quantity is how often the model has had to generate from little or no encoder information rather than the presence of a particular branch in the collator. It is also consistent with the absence of unconditional sampling from Chemformer, BARTSmiles and MolGen, all of which were built for sequence-to-sequence tasks where an input molecule is always supplied and the question never arises.

On generation performance, we no longer detect the clear fidelity-novelty trade-off seen previously. Against the SAFE decoder-only model trained on identical data, tokenizer, step budget and sampler, FragBART produces substantially more novel molecules, reproduces 61\% fewer training structures, and reaches a genuine yield 21\% higher, while the two are not distinguishable on raw FCD at this level of replication. Against SMILES-LSTM, a recurrent model predating all of this work, FragBART leads on validity, yield, novelty and genuine yield, and the gap that remains is 0.107 in raw FCD. Among the four models in the comparison whose raw FCD is below 1, FragBART has the highest genuine yield, and three of those four are statistically indistinguishable from one another on fidelity. The recurrent baseline therefore retains a real but narrow advantage on distribution matching alone, which is consistent with the original GuacaMol finding and should still temper any reading of representation or architecture as the dominant factor in generation quality.

Two features of the comparison bear on how generators of this kind are judged more generally. Exact-match novelty counts any molecule not present verbatim in the training corpus, and across the models here between 13\% and 59\% of those molecules sit within Tanimoto 0.7 of a training molecule. The inflation is model-dependent, so it changes the ordering and not merely the level. More sharply, SELF-BART attains the highest novelty and the highest genuine yield in the table while reaching a raw FCD of 29.3 and a KL score of 0.41, because a model that has not learned the reference distribution at all produces molecules that are novel by construction. Novelty and yield are therefore necessary but not sufficient, and a benchmark that reports them without a distribution distance can be led to the wrong conclusion by a model that has learned nothing.

Several limitations bound these conclusions. First, architecture, objective and corruption schedule are not varied independently in the comparison against the SAFE decoder-only model, so its differences cannot be attributed to any one of them and are best read as the combined effect of all three. Second, we did not train a model at \texttt{p\_full}$=1$, so the decoder-only limit of this architecture is inferred from the trend across the five values tested and from the decoder-only comparison model rather than measured directly. Third, \texttt{mask\_fraction}$=0.75$ is the largest masking budget we evaluated and fidelity is still improving at that edge, so whether a still larger budget helps is untested. Masking every fragment is not equivalent to \texttt{p\_full}$=1$, since the encoder would still receive the fragment count and the separator structure. Fourth, we did not train a token-masked arm on SAFE at the selected configuration, so nothing here establishes that fragment boundaries are better or worse than arbitrary token spans as a masking unit, and this work characterizes a design point rather than ranking the alternatives. Fifth, sampler settings materially affect every metric reported here, and although the three most closely related models share settings taken from the published defaults of the decoder-only baseline, the remaining models use their own, so part of the spread in Table~\ref{tab:main} reflects decoding choices rather than models. Finally, our evaluation is restricted to unconditional sampling, so the practical value of a SAFE-based model for the fragment-constrained tasks the representation was designed to enable, such as scaffold decoration and linker design, is left unmeasured here, and the reconstruction result should not be read as a quantitative bound on that capability. The chance baseline for fragment recovery is estimated by permuting molecule and output pairings within each masking level, which captures the recovery attributable to fragment frequency but not any further structure shared across the corpus, so it is a lower bound on the true chance rate.

A separate question is whether fragment-denoising pretraining yields useful encoder representations even when exact reconstruction is poor. Whether such representations improve molecular property prediction, as token-level masked language modeling on SAFE does~\cite{kaushalFragBERTaFragmentawareMolecular2026}, is not tested here and provides a natural direction for future work. As molecular representations grow more chemically structured, the objectives trained on them carry increasingly specific promises about what the resulting models can do. More broadly, FragBART shows that a model can learn the molecular distribution encoded by a chemically structured representation without acquiring the fragment-level operation that its training objective appears to specify. A chemically meaningful denoising objective does not necessarily produce the chemically meaningful capability it appears to train.


\roles{
A.P. designed and implemented the model, the training pipeline and the evaluation protocol, carried out all experiments and analyses, and prepared the figures and tables. N.K. and A.P. conceived the study and wrote the manuscript together. N.K. supervised the work. Both authors read and approved the final version.}

\data{All code for training, evaluation, generation, and statistical tests, along with trained model weights, datasets, generated molecule sets required to reproduce the results reported here are openly available at \url{https://github.com/kaushal-mind-lab/FragBART}.}

\AIuse{During the preparation of this manuscript, the authors used Claude (Opus 5, Anthropic) and ChatGPT (OpenAI) to edit, restructure, and polish the writing and review the code for correctness. The authors reviewed, validated and critically assessed all AI-assisted writing and take full responsibility for the content of the manuscript.}


\section*{Appendix}

\appendix
\renewcommand{\thetable}{S\arabic{table}}
\renewcommand{\thefigure}{S\arabic{figure}}
\renewcommand{\theHtable}{S\arabic{table}}
\renewcommand{\theHfigure}{S\arabic{figure}}
\setcounter{table}{0}
\setcounter{figure}{0}

\section{Full corruption grid}\label{app:grid}

Table~\ref{tab:grid} gives the numerical values underlying Figure~\ref{fig:grid}, covering all 25 combinations of \texttt{p\_full} and \texttt{mask\_fraction}, with each entry averaged over the three training seeds. The five settings at \texttt{p\_full}$=0$ are reported on the same scale as the rest, so the one to two order of magnitude gap in raw validation FCD can be read directly.

\begin{table}[!htbp]
\centering
\caption{\textbf{Generation metrics across all 25 corruption settings under the two-window validation-selection protocol.} Each checkpoint and generation seed produces at least 20,000 ordered raw attempts. Validity and novelty use the first 10,000 attempts after largest-component selection before validity checking; raw validation FCD uses the first 10,000 valid molecules from the same stream, retaining duplicates and applying no novelty filter, against the fixed 10,000-molecule validation reference draw (seed 42). FragBART sampling uses temperature 1.0, top-$p$ = 1.0, top-$k$ = 50, and batch size 256. Values are mean $\pm$ sample standard deviation across training seeds 42--44; each checkpoint first averages generation seeds 42--44. The bold row is the condition selected by the lowest unrounded mean validation FCD.}
\label{tab:grid}
\setlength{\tabcolsep}{2.5pt}
\begin{tabular}{lllll}
\toprule
$p_{\mathrm{full}}$ & \texttt{mask\_fraction} & Validity & Novelty & Raw validation FCD \\
\midrule
0.00 & 0.15 & $0.8924\pm0.1557$ & $0.972\pm0.007$ & $41.7\pm2.07$ \\
0.00 & 0.30 & $0.6907\pm0.4945$ & $0.979\pm0.013$ & $48.5\pm1.02$ \\
0.00 & 0.50 & $0.6095\pm0.1674$ & $0.987\pm0.010$ & $33.0\pm12.3$ \\
0.00 & 0.60 & $0.6557\pm0.3623$ & $0.991\pm0.007$ & $35.4\pm6.5$ \\
0.00 & 0.75 & $0.9504\pm0.0136$ & $0.991\pm0.006$ & $10.6\pm0.685$ \\
0.15 & 0.15 & $0.9775\pm0.0007$ & $0.975\pm0.000$ & $0.846\pm0.0176$ \\
0.15 & 0.30 & $0.9803\pm0.0024$ & $0.974\pm0.001$ & $0.792\pm0.00596$ \\
0.15 & 0.50 & $0.9843\pm0.0004$ & $0.972\pm0.001$ & $0.741\pm0.0144$ \\
0.15 & 0.60 & $0.9860\pm0.0007$ & $0.972\pm0.000$ & $0.726\pm0.0183$ \\
0.15 & 0.75 & $0.9863\pm0.0004$ & $0.970\pm0.000$ & $0.695\pm0.00461$ \\
0.35 & 0.15 & $0.9841\pm0.0008$ & $0.963\pm0.001$ & $0.663\pm0.00665$ \\
0.35 & 0.30 & $0.9849\pm0.0004$ & $0.960\pm0.001$ & $0.644\pm0.0119$ \\
0.35 & 0.50 & $0.9880\pm0.0005$ & $0.961\pm0.001$ & $0.630\pm0.00492$ \\
0.35 & 0.60 & $0.9880\pm0.0008$ & $0.962\pm0.001$ & $0.615\pm0.0132$ \\
0.35 & 0.75 & $0.9889\pm0.0005$ & $0.959\pm0.000$ & $0.611\pm0.0178$ \\
0.50 & 0.15 & $0.9865\pm0.0003$ & $0.955\pm0.001$ & $0.614\pm0.00243$ \\
0.50 & 0.30 & $0.9866\pm0.0001$ & $0.953\pm0.002$ & $0.590\pm0.0126$ \\
0.50 & 0.50 & $0.9883\pm0.0010$ & $0.953\pm0.001$ & $0.581\pm0.00658$ \\
0.50 & 0.60 & $0.9882\pm0.0002$ & $0.952\pm0.003$ & $0.578\pm0.00505$ \\
0.50 & 0.75 & $0.9891\pm0.0008$ & $0.950\pm0.001$ & $0.574\pm0.0127$ \\
0.60 & 0.15 & $0.9868\pm0.0010$ & $0.948\pm0.002$ & $0.594\pm0.00199$ \\
0.60 & 0.30 & $0.9866\pm0.0004$ & $0.948\pm0.001$ & $0.575\pm0.00923$ \\
0.60 & 0.50 & $0.9890\pm0.0014$ & $0.948\pm0.001$ & $0.573\pm0.0121$ \\
0.60 & 0.60 & $0.9893\pm0.0002$ & $0.948\pm0.001$ & $0.567\pm0.00699$ \\
\textbf{0.60} & \textbf{0.75} & $\mathbf{0.9893\pm0.0000}$ & $\mathbf{0.946\pm0.001}$ & $\mathbf{0.558\pm0.00782}$ \\
\bottomrule
\end{tabular}
\end{table}

\section{Training and validation loss}\label{app:loss}

\begin{figure}[!htbp]
\centering
\includegraphics[width=0.9\textwidth,alt={Training and validation loss against optimizer step on a logarithmic scale for two models, one with full-mask exposure and one without.}]{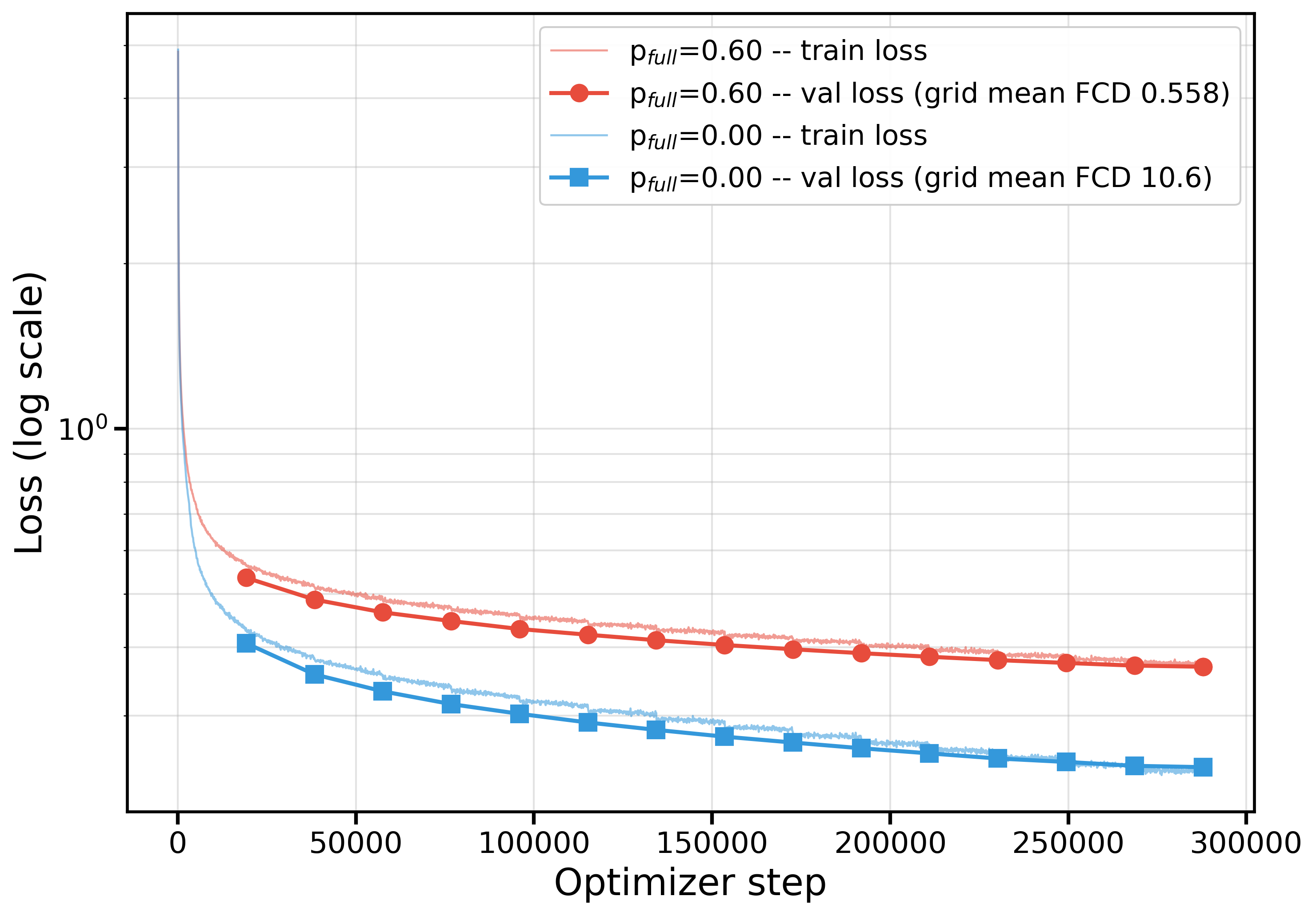}
\caption{\textbf{Training and validation loss} for the selected configuration (\texttt{p\_full}$=0.60$) and a no-full-mask control (\texttt{p\_full}$=0.00$), both at \texttt{mask\_fraction}$=0.75$. The loss curves are from training seed 42. Both runs converge smoothly, but their loss curves are clearly separated; the losses evaluate different full-mask mixtures.}
\label{fig:loss-curves}
\end{figure}

Figure~\ref{fig:loss-curves} shows training and validation loss against optimizer step for a model trained with full-mask exposure and for one trained without it, at matched \texttt{mask\_fraction}. The model trained without full-mask exposure reaches the lower loss of the two and converges just as smoothly, while generating molecules at a raw validation FCD orders of magnitude worse. The two losses are not directly comparable, because each is evaluated on the corruption mixture its own model was trained with and the \texttt{p\_full}$=0$ model is never asked to generate from a bare mask token. That incomparability makes the point that denoising loss cannot be used to rank corruption settings or to anticipate generative quality, and a practitioner reading the curves alone would prefer the model that fails. Note that the loss is on a logarithmic scale.

\section{Full statistical results}\label{app:statistics}

Table~\ref{tab:welch} reports the Welch analysis of variance across the eight models in panel (a) of Table~\ref{tab:main}, and Table~\ref{tab:games-howell} reports every Games-Howell pairwise comparison. The unit of replication is the generation seed, with five seeds per model, so these tests quantify sampling variability of the evaluated checkpoints and not variability across independent training runs.

\begin{table}[!htbp]
\centering
\caption{\textbf{Welch analysis of variance across the eight models in Table~\ref{tab:main}, panel (a) for the three primary outcomes.}}
\label{tab:welch}
\begin{tabular}{lccc}
\toprule
Outcome & $F$ & df$_1$, df$_2$ & $p$ \\
\midrule
Genuine yield per 10,000 & 22,472.9 & 7, 13.55 & $1.82\times10^{-26}$ \\
Novelty (wrt train) & 20,633.6 & 7, 12.10 & $1.10\times10^{-23}$ \\
Raw FCD (wrt test) & 116,689.2 & 7, 13.09 & $2.48\times10^{-30}$ \\
\bottomrule
\end{tabular}
\end{table}

\small
\setlength{\LTcapwidth}{\textwidth}
\setlength{\LTleft}{0pt}
\setlength{\LTright}{0pt}

\begingroup
\makeatletter
\renewcommand{\fnum@table}{\textbf{Table~\thetable}}
\makeatother

\begin{longtable}{lccccc}
\caption{\footnotesize\textbf{Games--Howell pairwise comparisons across the eight models in Table~\ref{tab:main}, panel (a) for the three primary outcomes.} The difference is the first model minus the second. Confidence intervals are unadjusted 95\% Welch intervals, and $p_{\mathrm{adj}}$ is the Games--Howell adjusted $p$-value over all 28 comparisons. The unit of replication is the generation seed, with five seeds per model.}\label{tab:games-howell}\\
\toprule
Comparison & Difference & 95\% CI & $T$ & df & $p_{\mathrm{adj}}$ \\
\midrule
\endfirsthead
\toprule
Comparison & Difference & 95\% CI & $T$ & df & $p_{\mathrm{adj}}$ \\
\midrule
\endhead
\bottomrule
\endfoot
\multicolumn{6}{l}{\textit{Genuine yield per 10,000}} \\
\midrule
FragBART vs.\ SAFE-GPT & $+$1315.4 & [1267.5, 1363.3] & 67.48 & 5.88 & $1.26\times10^{-8}$ \\
FragBART vs.\ GenMol & $+$4124.0 & [4008.9, 4239.1] & 96.44 & 4.35 & $1.94\times10^{-7}$ \\
FragBART vs.\ SELF-BART & $-$1851.0 & [$-$1897.6, $-$1804.4] & $-$97.22 & 5.98 & $1.08\times10^{-9}$ \\
FragBART vs.\ VAE & $+$1427.6 & [1352.4, 1502.8] & 49.46 & 4.79 & $1.14\times10^{-6}$ \\
FragBART vs.\ AAE & $+$5869.8 & [5833.1, 5906.5] & 377.76 & 7.02 & $<10^{-10}$ \\
FragBART vs.\ MolGPT & $-$222.8 & [$-$255.2, $-$190.4] & $-$16.00 & 7.64 & $5.73\times10^{-6}$ \\
FragBART vs.\ SMILES-LSTM & $+$696.8 & [652.9, 740.7] & 38.52 & 6.21 & $1.62\times10^{-7}$ \\
SAFE-GPT vs.\ GenMol & $+$2808.6 & [2694.3, 2922.9] & 61.92 & 5.35 & $8.56\times10^{-8}$ \\
SAFE-GPT vs.\ SELF-BART & $-$3166.4 & [$-$3222.5, $-$3110.3] & $-$130.25 & 7.99 & $<10^{-10}$ \\
SAFE-GPT vs.\ VAE & $+$112.2 & [34.6, 189.8] & 3.44 & 6.77 & 0.112 \\
SAFE-GPT vs.\ AAE & $+$4554.4 & [4503.6, 4605.2] & 210.09 & 7.36 & $<10^{-10}$ \\
SAFE-GPT vs.\ MolGPT & $-$1538.2 & [$-$1587.2, $-$1489.2] & $-$74.85 & 6.70 & $6.68\times10^{-10}$ \\
SAFE-GPT vs.\ SMILES-LSTM & $-$618.6 & [$-$673.0, $-$564.2] & $-$26.24 & 7.93 & $8.59\times10^{-8}$ \\
GenMol vs.\ SELF-BART & $-$5975.0 & [$-$6089.3, $-$5860.7] & $-$132.30 & 5.27 & $1.91\times10^{-9}$ \\
GenMol vs.\ VAE & $-$2696.4 & [$-$2815.2, $-$2577.6] & $-$53.82 & 6.91 & $3.56\times10^{-9}$ \\
GenMol vs.\ AAE & $+$1745.8 & [1631.4, 1860.2] & 39.86 & 4.75 & $3.52\times10^{-6}$ \\
GenMol vs.\ MolGPT & $-$4346.8 & [$-$4461.5, $-$4232.1] & $-$100.49 & 4.54 & $8.72\times10^{-8}$ \\
GenMol vs.\ SMILES-LSTM & $-$3427.2 & [$-$3541.4, $-$3313.0] & $-$76.55 & 5.12 & $5.30\times10^{-8}$ \\
SELF-BART vs.\ VAE & $+$3278.6 & [3201.4, 3355.8] & 101.47 & 6.65 & $<10^{-10}$ \\
SELF-BART vs.\ AAE & $+$7720.8 & [7671.1, 7770.5] & 362.98 & 7.47 & $<10^{-10}$ \\
SELF-BART vs.\ MolGPT & $+$1628.2 & [1580.4, 1676.0] & 80.93 & 6.82 & $2.82\times10^{-10}$ \\
SELF-BART vs.\ SMILES-LSTM & $+$2547.8 & [2494.3, 2601.3] & 109.83 & 7.97 & $<10^{-10}$ \\
VAE vs.\ AAE & $+$4442.2 & [4366.8, 4517.6] & 146.21 & 5.67 & $2.77\times10^{-10}$ \\
VAE vs.\ MolGPT & $-$1650.4 & [$-$1725.5, $-$1575.3] & $-$55.78 & 5.22 & $2.10\times10^{-7}$ \\
VAE vs.\ SMILES-LSTM & $-$730.8 & [$-$807.4, $-$654.2] & $-$23.01 & 6.39 & $2.86\times10^{-6}$ \\
AAE vs.\ MolGPT & $-$6092.6 & [$-$6131.6, $-$6053.6] & $-$361.68 & 7.78 & $<10^{-10}$ \\
AAE vs.\ SMILES-LSTM & $-$5173.0 & [$-$5220.4, $-$5125.6] & $-$253.29 & 7.68 & $<10^{-10}$ \\
MolGPT vs.\ SMILES-LSTM & $+$919.6 & [874.3, 964.9] & 47.84 & 7.08 & $5.45\times10^{-9}$ \\
\midrule
\multicolumn{6}{l}{\textit{Novelty (wrt train)}} \\
\midrule
FragBART vs.\ SAFE-GPT & $+$0.0831 & [0.0802, 0.0861] & 65.65 & 7.64 & $1.28\times10^{-10}$ \\
FragBART vs.\ GenMol & $+$0.0179 & [0.0149, 0.0210] & 13.71 & 7.85 & $1.42\times10^{-5}$ \\
FragBART vs.\ SELF-BART & $-$0.0532 & [$-$0.0559, $-$0.0504] & $-$53.78 & 4.02 & $5.73\times10^{-6}$ \\
FragBART vs.\ VAE & $+$0.0567 & [0.0527, 0.0607] & 33.33 & 7.23 & $5.18\times10^{-8}$ \\
FragBART vs.\ AAE & $+$0.3686 & [0.3652, 0.3720] & 247.51 & 7.88 & $<10^{-10}$ \\
FragBART vs.\ MolGPT & $-$0.0403 & [$-$0.0430, $-$0.0376] & $-$36.55 & 5.87 & $4.66\times10^{-7}$ \\
FragBART vs.\ SMILES-LSTM & $+$0.0169 & [0.0137, 0.0201] & 12.12 & 8.00 & $3.08\times10^{-5}$ \\
SAFE-GPT vs.\ GenMol & $-$0.0652 & [$-$0.0679, $-$0.0625] & $-$55.77 & 7.95 & $2.15\times10^{-10}$ \\
SAFE-GPT vs.\ SELF-BART & $-$0.1363 & [$-$0.1385, $-$0.1341] & $-$171.54 & 4.04 & $5.14\times10^{-8}$ \\
SAFE-GPT vs.\ VAE & $-$0.0264 & [$-$0.0302, $-$0.0225] & $-$16.52 & 6.36 & $2.38\times10^{-5}$ \\
SAFE-GPT vs.\ AAE & $+$0.2855 & [0.2823, 0.2887] & 208.68 & 7.22 & $<10^{-10}$ \\
SAFE-GPT vs.\ MolGPT & $-$0.1234 & [$-$0.1256, $-$0.1212] & $-$132.36 & 6.68 & $<10^{-10}$ \\
SAFE-GPT vs.\ SMILES-LSTM & $-$0.0662 & [$-$0.0691, $-$0.0632] & $-$52.26 & 7.64 & $7.50\times10^{-10}$ \\
GenMol vs.\ SELF-BART & $-$0.0711 & [$-$0.0735, $-$0.0687] & $-$82.66 & 4.03 & $9.94\times10^{-7}$ \\
GenMol vs.\ VAE & $+$0.0388 & [0.0349, 0.0427] & 23.78 & 6.67 & $1.44\times10^{-6}$ \\
GenMol vs.\ AAE & $+$0.3507 & [0.3474, 0.3539] & 249.18 & 7.51 & $<10^{-10}$ \\
GenMol vs.\ MolGPT & $-$0.0582 & [$-$0.0606, $-$0.0559] & $-$58.89 & 6.36 & $7.83\times10^{-9}$ \\
GenMol vs.\ SMILES-LSTM & $-$0.0010 & [$-$0.0040, 0.0020] & $-$0.78 & 7.85 & 0.990 \\
SELF-BART vs.\ VAE & $+$0.1099 & [0.1060, 0.1137] & 79.21 & 4.01 & $1.25\times10^{-6}$ \\
SELF-BART vs.\ AAE & $+$0.4218 & [0.4187, 0.4249] & 377.82 & 4.02 & $2.31\times10^{-9}$ \\
SELF-BART vs.\ MolGPT & $+$0.0129 & [0.0115, 0.0142] & 26.04 & 4.10 & $9.12\times10^{-5}$ \\
SELF-BART vs.\ SMILES-LSTM & $+$0.0701 & [0.0674, 0.0728] & 70.86 & 4.02 & $1.89\times10^{-6}$ \\
VAE vs.\ AAE & $+$0.3119 & [0.3077, 0.3160] & 175.29 & 7.65 & $<10^{-10}$ \\
VAE vs.\ MolGPT & $-$0.0970 & [$-$0.1008, $-$0.0932] & $-$65.97 & 4.99 & $1.66\times10^{-7}$ \\
VAE vs.\ SMILES-LSTM & $-$0.0398 & [$-$0.0438, $-$0.0358] & $-$23.38 & 7.23 & $6.52\times10^{-7}$ \\
AAE vs.\ MolGPT & $-$0.4089 & [$-$0.4120, $-$0.4059] & $-$335.61 & 5.50 & $<10^{-10}$ \\
AAE vs.\ SMILES-LSTM & $-$0.3517 & [$-$0.3551, $-$0.3482] & $-$236.08 & 7.89 & $<10^{-10}$ \\
MolGPT vs.\ SMILES-LSTM & $+$0.0572 & [0.0545, 0.0599] & 51.88 & 5.86 & $6.05\times10^{-8}$ \\
\midrule
\multicolumn{6}{l}{\textit{Raw FCD (wrt test)}} \\
\midrule
FragBART vs.\ SAFE-GPT & $+$0.0341 & [0.0105, 0.0578] & 3.34 & 7.95 & 0.111 \\
FragBART vs.\ GenMol & $-$18.6676 & [$-$18.8822, $-$18.4530] & $-$240.01 & 4.06 & $1.18\times10^{-8}$ \\
FragBART vs.\ SELF-BART & $-$28.7810 & [$-$28.8614, $-$28.7006] & $-$955.33 & 4.45 & $<10^{-10}$ \\
FragBART vs.\ VAE & $+$0.0039 & [$-$0.0222, 0.0301] & 0.35 & 7.58 & 1 \\
FragBART vs.\ AAE & $-$1.9783 & [$-$2.0474, $-$1.9091] & $-$75.48 & 4.60 & $2.63\times10^{-7}$ \\
FragBART vs.\ MolGPT & $-$5.0793 & [$-$5.1428, $-$5.0157] & $-$209.43 & 4.71 & $1.56\times10^{-9}$ \\
FragBART vs.\ SMILES-LSTM & $+$0.1066 & [0.0875, 0.1257] & 13.80 & 5.77 & 0.000145 \\
SAFE-GPT vs.\ GenMol & $-$18.7017 & [$-$18.9163, $-$18.4872] & $-$240.29 & 4.08 & $1.12\times10^{-8}$ \\
SAFE-GPT vs.\ SELF-BART & $-$28.8151 & [$-$28.8954, $-$28.7348] & $-$952.26 & 4.52 & $<10^{-10}$ \\
SAFE-GPT vs.\ VAE & $-$0.0302 & [$-$0.0571, $-$0.0034] & $-$2.61 & 7.80 & 0.277 \\
SAFE-GPT vs.\ AAE & $-$2.0124 & [$-$2.0815, $-$1.9433] & $-$76.34 & 4.70 & $1.86\times10^{-7}$ \\
SAFE-GPT vs.\ MolGPT & $-$5.1134 & [$-$5.1768, $-$5.0499] & $-$209.42 & 4.83 & $9.89\times10^{-10}$ \\
SAFE-GPT vs.\ SMILES-LSTM & $+$0.0725 & [0.0519, 0.0930] & 8.81 & 5.54 & 0.00203 \\
GenMol vs.\ SELF-BART & $-$10.1134 & [$-$10.3248, $-$9.9020] & $-$122.10 & 5.12 & $4.88\times10^{-9}$ \\
GenMol vs.\ VAE & $+$18.6715 & [18.4572, 18.8858] & 239.48 & 4.10 & $1.01\times10^{-8}$ \\
GenMol vs.\ AAE & $+$16.6893 & [16.4778, 16.9009] & 204.82 & 4.84 & $1.04\times10^{-9}$ \\
GenMol vs.\ MolGPT & $+$13.5883 & [13.3766, 13.8001] & 168.01 & 4.71 & $4.36\times10^{-9}$ \\
GenMol vs.\ SMILES-LSTM & $+$18.7742 & [18.5592, 18.9892] & 242.12 & 4.02 & $1.40\times10^{-8}$ \\
SELF-BART vs.\ VAE & $+$28.7849 & [28.7048, 28.8650] & 940.24 & 4.72 & $<10^{-10}$ \\
SELF-BART vs.\ AAE & $+$26.8027 & [26.7131, 26.8923] & 692.56 & 7.83 & $<10^{-10}$ \\
SELF-BART vs.\ MolGPT & $+$23.7017 & [23.6147, 23.7888] & 633.66 & 7.60 & $<10^{-10}$ \\
SELF-BART vs.\ SMILES-LSTM & $+$28.8876 & [28.8065, 28.9687] & 979.06 & 4.11 & $<10^{-10}$ \\
VAE vs.\ AAE & $-$1.9822 & [$-$2.0512, $-$1.9132] & $-$74.05 & 4.96 & $1.00\times10^{-7}$ \\
VAE vs.\ MolGPT & $-$5.0832 & [$-$5.1466, $-$5.0198] & $-$204.51 & 5.13 & $2.16\times10^{-10}$ \\
VAE vs.\ SMILES-LSTM & $+$0.1027 & [0.0786, 0.1268] & 10.87 & 5.14 & 0.00102 \\
AAE vs.\ MolGPT & $-$3.1010 & [$-$3.1802, $-$3.0217] & $-$90.34 & 7.94 & $<10^{-10}$ \\
AAE vs.\ SMILES-LSTM & $+$2.0849 & [2.0151, 2.1547] & 81.79 & 4.14 & $7.40\times10^{-7}$ \\
MolGPT vs.\ SMILES-LSTM & $+$5.1859 & [5.1217, 5.2500] & 220.90 & 4.17 & $1.09\times10^{-8}$ \\
\end{longtable}
\noindent{\footnotesize\textit{Notes.} Each mean difference is first model minus second. The reported 95\% confidence intervals are \emph{unadjusted Welch intervals}, whereas $p_{\mathrm{adj}}$ is adjusted using Games--Howell across 28 pairwise comparisons within each outcome. Each model has five generation-seed observations. Adjusted $p$-values below $10^{-10}$ are reported as $<10^{-10}$.}
\normalsize
\endgroup



\bibliography{references}

\end{document}